\pdfoutput=1
\documentclass[10pt,twocolumn,letterpaper]{article}

\usepackage[pagenumbers]{cvpr}

\usepackage{booktabs}
\usepackage{multirow}
\usepackage{xcolor}

\usepackage{tikz}
\definecolor{headeraccent}{HTML}{147C63}
\definecolor{wbink}{HTML}{1A1A1A}
\definecolor{deskevalnavy}{HTML}{222742}
\definecolor{deskevalorange}{HTML}{E67628}
\definecolor{linkorange}{HTML}{D97736}

\IfFileExists{TencentSans-W7.tfm}{%
  \IfFileExists{T1-WGL4.enc}{%
    \pdfmapline{+TencentSans-W7 <TencentSans-W7.pfb <T1-WGL4.enc}%
  }{%
    \pdfmapline{+TencentSans-W7 <TencentSans-W7.pfb <q-ec.enc}%
  }%
  \newcommand{\wbheadfont}{\usefont{T1}{TencentSans-W7}{m}{n}}%
}{%
  \newcommand{\wbheadfont}{\sffamily\bfseries}%
}

\IfFileExists{Fredoka-Bold.tfm}{%
  \pdfmapline{+Fredoka-Bold <Fredoka-Bold.ttf <ec.enc}%
  \newcommand{\deskevaltitlefont}{\usefont{T1}{Fredoka-Bold}{m}{n}}%
}{%
  \newcommand{\deskevaltitlefont}{\wbheadfont}%
}

\newcommand{\iconGlobe}{%
  \tikz[baseline=-0.38ex, scale=0.138, line cap=round, line join=round]{%
    \draw[line width=0.72pt] (0,0) circle (1);
    \draw[line width=0.66pt] (-0.98,0) -- (0.98,0);
    \draw[line width=0.66pt] (0,0) ellipse (0.46 and 1);
  }%
}

\makeatletter
\iftoggle{cvprfinal}{%
  \def\maketitlesupplementary{%
    \newpage
    \twocolumn[{%
      \centering
      \vspace*{-0.14in}%
      {\fontsize{11.5}{14}\selectfont\bfseries DeskEval-Slides: A Production-Aligned, Fine-Grained Benchmark for AI Presentation Generation}\\[3pt]
      {\fontsize{10.5}{13}\selectfont Supplementary Material}\\[6pt]
      \rule{\textwidth}{0.4pt}\\[10pt]
    }]%
  }
  \def\@maketitle{%
     \newpage
     \null
     \iftoggle{cvprrebuttal}{\vspace*{-.3in}}{\vskip -.18in}
     \begin{center}
        \iftoggle{cvprrebuttal}{{\large \bf \@title \par}}{{\@title \par}}
        \iftoggle{cvprrebuttal}{\vspace*{-22pt}}{\vspace*{6pt}}{
          \normalsize
          \lineskip .35em
          \begin{tabular}[t]{@{}c@{}}
            \iftoggle{cvprfinal}{
              \@author
            }{
              \iftoggle{cvprrebuttal}{}{
                Anonymous \confName~submission
              }
            }
          \end{tabular}
          \par
        }
        \vskip 0.55em
        \vspace*{0pt}
     \end{center}
  }%
  \def\abstract{%
     \iftoggle{cvprpagenumbers}{}{%
       \thispagestyle{empty}
     }
     \centerline{\large\bf Abstract}%
     \vspace*{10pt}\noindent%
     \it\ignorespaces%
  }%
}{}
\makeatother
\usepackage{xspace}
\newcommand{\paper}{DeskEval-Slides\xspace}

\usepackage{graphicx}
\usepackage{subcaption}

\usepackage{array}
\usepackage{colortbl}

\newlength\savewidth\newcommand\shline{\noalign{\global\savewidth\arrayrulewidth
  \global\arrayrulewidth 1pt}\hline\noalign{\global\arrayrulewidth\savewidth}}

\definecolor{mypink}{RGB}{230,152,181}
\definecolor{wbgreen}{HTML}{20A685}
\makeatletter
\newcommand\wbheadn[1]{\noalign{{\color{wbgreen!18}\hrule height #1\dimexpr\ht\@arstrutbox+\dp\@arstrutbox\relax}%
  \vskip-#1\dimexpr\ht\@arstrutbox+\dp\@arstrutbox\relax}}

\makeatother

\definecolor{overallbg}{RGB}{239,247,242}

\definecolor{validcolor}{HTML}{9e4c16}
\definecolor{lonecolor}{HTML}{315CAF}
\definecolor{ltwocolor}{HTML}{258C85}
\definecolor{lthreecolor}{HTML}{6952A3}
\definecolor{costcolor}{HTML}{2f3a4c}

\usepackage{tabularx}
\usepackage{longtable}
\usepackage{multicol}

\usepackage{pifont}

\newcommand{\yes}{\textcolor{green!50!black}{\ding{51}}}
\newcommand{\no}{\textcolor{black!75}{--}}
\newcommand{\partialyes}{\(\circ\)}

\definecolor{cvprblue}{rgb}{0.21,0.49,0.74}
\usepackage[breaklinks,colorlinks,allcolors=cvprblue]{hyperref}
\hypersetup{
  pdftitle={DeskEval-Slides: A Production-Aligned, Fine-Grained Benchmark for AI Presentation Generation},
  pdfauthor={WorkBuddy, Youtu Lab, Tencent Docs, IMA}
}

\title{%
  \includegraphics[height=1.35cm]{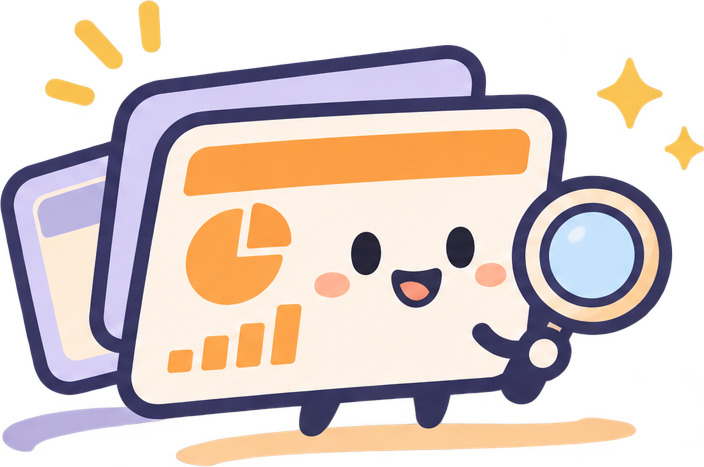}\\[2pt]
  \tikz[baseline]{\node[inner sep=0pt, xslant=0.12]{\deskevaltitlefont\fontsize{20.5}{24}\selectfont\color{deskevalnavy}DeskEval-\color{deskevalorange}Slides};}\\[7.5pt]
  {\wbheadfont\fontsize{11.5}{15}\selectfont\color{wbink} A Production-Aligned, Fine-Grained Benchmark for AI Presentation Generation}%
}

\author{%
\parbox{\textwidth}{\centering\sffamily
{\fontsize{10}{13}\selectfont\color{black!70}%
\raisebox{-0.28\height}{\includegraphics[height=1.6em]{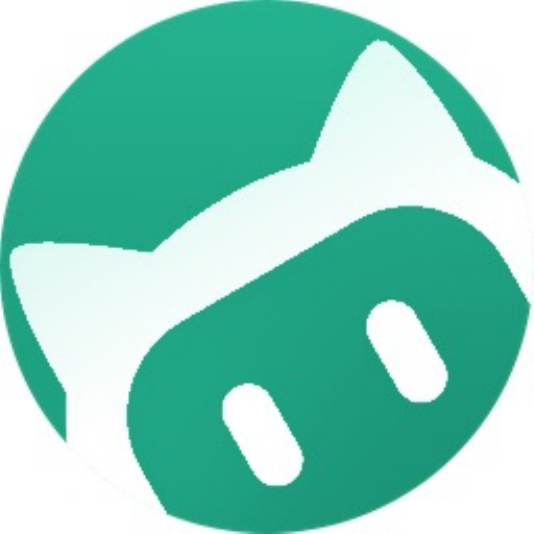}}\hspace{0.35em}WorkBuddy%
\enspace\textperiodcentered{}\enspace
\raisebox{-0.28\height}{\includegraphics[height=1.6em]{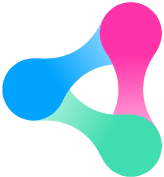}}\hspace{0.35em}Youtu Lab%
\enspace\textperiodcentered{}\enspace
\raisebox{-0.26\height}{\includegraphics[height=1.5em]{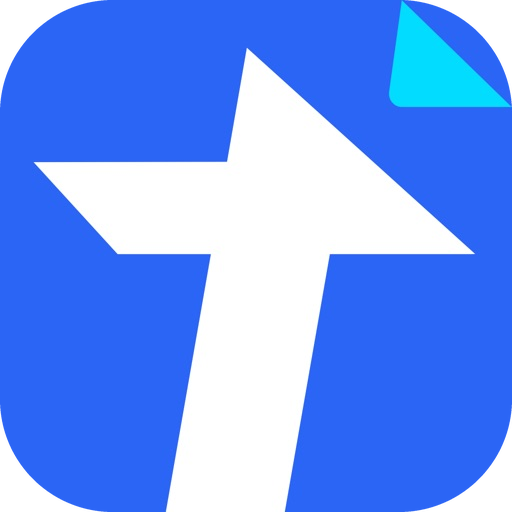}}\hspace{0.35em}Tencent Docs%
\enspace\textperiodcentered{}\enspace
\raisebox{-0.26\height}{\includegraphics[height=1.5em]{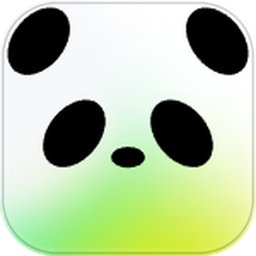}}\hspace{0.35em}IMA}\\[6pt]
{\fontsize{9.2}{11.2}\selectfont
\href{https://workbuddybench.com/deskeval-slides.html}{\color{linkorange}\iconGlobe\hspace{0.35em}Project page}}}%
}

\begin{document}
\maketitle
{\renewcommand{\thefootnote}{}%
\footnotetext{Corresponding authors: Haoyu Cao, Ruicheng Feng and Kai Wang \{rechycao, rchfeng, victorkwang\}@tencent.com.}}

\begin{abstract}
Large language model (LLM) agents are increasingly used
in office workflows, where generating reliable and usable
artifacts is essential. Presentation generation exemplifies
this challenge, yet its evaluation remains difficult.
Existing benchmarks assess multiple quality dimensions,
but aggregate scores can obscure capability-specific failures,
while basic validity checks offer limited differentiation
among stronger systems.
We introduce \textbf{\paper}, a production-aligned benchmark
comprising 192 full-deck generation tasks across eight
application domains, balancing alignment with real-world
request distributions and diverse capability coverage.
To enable fine-grained diagnosis, we develop an
evidence-grounded evaluation hierarchy. Following an initial validity gate (L0), it assesses
\textbf{structural quality (L1)},
\textbf{content reliability (L2)}, and
\textbf{visual quality (L3)}.
The levels represent progressively demanding criteria
rather than strict sequential filters. The evaluation draws on
editable structures, rendered layouts, source materials,
and visual judgments.
Traceable diagnostics, severity-aware penalties, and
deduplication support interpretable capability scores.
Experiments across twelve agent configurations reveal distinct strengths across evaluation levels, including visual differences among systems with complete file validity.
Across all valid presentations, cumulative coverage of evaluator-reported quality issues increases from 50.4\% at L1 to 98.4\% across all levels.
Expert annotations and controlled content perturbations
further support the evaluator's utility.
\paper thus establishes a production-aligned benchmark for fine-grained capability profiling 
and actionable failure analysis beyond basic file validity.%
\iftoggle{cvprfinal}{ Project page: \url{https://workbuddybench.com/deskeval-slides.html}.}{}
\end{abstract}

\begin{figure}[!t]
    \centering
    \includegraphics[width=0.95\columnwidth]{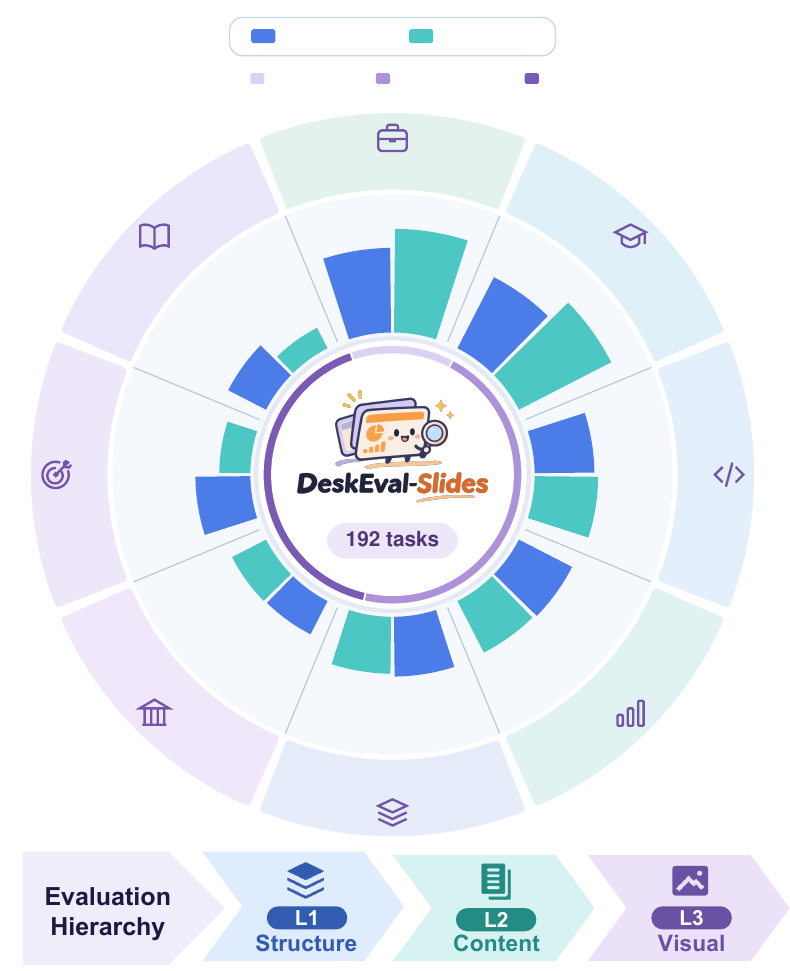}
    \caption{
\textbf{\paper at a glance.}
\textbf{Top:} 192 full-deck tasks across eight domains. Paired radial bars compare the \textit{Benchmark} distribution with the \textit{Reference} distribution of real-world users' requests from a productivity product.
\textbf{Bottom: } The three-level evaluation hierarchy
spans structural quality (L1), content reliability (L2),
and visual quality (L3).
}
    \label{fig:teaser}
\end{figure}

\section{Introduction}
\label{sec:introduction}

Large language model (LLM) agents are increasingly
investigated for knowledge work, spanning web and
enterprise workflows~\cite{zhou2024webarena,drouin2024workarena,xu2025agentcompany,wang2026computer}
as well as office, desktop, and spreadsheet tasks~\cite{wang2024officebench,xie2024osworld,ma2024spreadsheetbench,liang2025tabletalk,chen2025sheetagent,zhang2025ufo2}.
Beyond task completion, these applications demand
accurate, professional, and usable outputs.
Presentation generation exemplifies this challenge: systems such as
AutoPresent~\cite{ge2025autopresent} and
PPTAgent~\cite{zheng2025pptagent} transform instructions and supporting materials into valid structured slides.
However, producing a valid presentation file is not necessarily equivalent to delivering an effective presentation, which must preserve relevant source information, satisfy users' intent, maintain narrative coherence, and communicate effectively through visual designs.

Existing benchmarks have made substantial progress in evaluating presentation generation.
PPTEval, introduced with PPTAgent~\cite{zheng2025pptagent}, evaluates content, design, and coherence.
SlidesGen-Bench~\cite{yang2026slidesgenbench} measures content, aesthetics, and editability.
PresentBench~\cite{chen2026presentbench} uses material-grounded, task-specific checklists.
Other studies examine academic deck generation and editing~\cite{jang2026deckbench} or editable visual reconstruction~\cite{wang2026pptbench}.
Despite this progress, three limitations remain.
First, existing task collections, while diverse and realistic, do not necessarily reflect the empirical distributions of user intents, input modalities, and task complexity in deployed productivity systems.
Second, although existing evaluations cover multiple dimensions, they often lack localized, evidence-grounded diagnoses that distinguish structural defects, content reliability failures, and visual design weaknesses.
Third, beyond evaluating dimensions independently, existing approaches lack a progressive diagnostic framework that moves from foundational validity to higher-order quality while revealing failures missed by preceding levels.

These challenges motivate both a production-aligned task collection and an evidence-grounded, progressive evaluation framework.
The former reflects real-world distributions of user intents, input modalities, and task complexity.
The latter requires distinct forms of verification:
1) Object geometry and rendered layouts reveal structural defects;
2) Structured LLM judges~\cite{liu2023geval,kim2024prometheus2} and factuality evaluators~\cite{min2023factscore,wei2024safe,es2024ragas,saadfalcon2024ares} assess instruction following, source consistency, and factual accuracy;
3) Visual assessment captures design quality and communication effectiveness.
Together, these levels progressively evaluate presentations from foundational validity to higher-order quality, exposing failures that only become apparent once more basic requirements are satisfied.

We introduce \textbf{\paper}, a production-aligned benchmark and diagnostic evaluation framework for full-deck presentation generation.
As the first benchmark track in the \textbf{DeskEval} initiative toward systematic evaluation of AI agents on  real-world productivity tasks, \paper comprises 192 generation tasks across eight application domains, as shown in Figure~\ref{fig:teaser}.
Constructed through intent profiling of real-world requests, the benchmark closely matches observed distributions of topics, input modalities, and presentation lengths,  achieving an average total variation distance (TVD) of 0.118, while covering diverse attachment types and web-verification requirements.
Beyond isolated slide quality, it further captures cross-slide consistency and narrative organization throughout the full deck.

To operationalize the progressive evaluation described above, our framework begins with a file-integrity and rendering gate (L0), followed by three quality levels: \textbf{structural quality (L1)}, \textbf{content reliability (L2)}, and \textbf{visual quality (L3)}.
L1 integrates object geometry and rendered layouts to detect structural defects such as overflow and occlusion, with the score accounting for the most severe slide-level failures.
L2 assesses instruction following, source faithfulness, factual accuracy, and cross-slide content organization.
L3 evaluates visual expression and layout appropriateness through multimodal LLM evaluators and complementary visual checks.
Together, these axes progressively assess presentations from basic deliverability to higher-order communication quality, while providing localized, evidence-grounded diagnostics and distinct scores at each quality level.

Our evaluation of twelve frontier agent configurations reveals substantial differences in their capability profiles.
While top systems achieve 100\% L0 file validity, none is free of deeper flaws, and model rankings vary substantially across structural, content, and visual dimensions.
Among valid decks, L1 alone diagnoses defects in 50.4\%, while extending the evaluation through L2 and L3 increases diagnostic coverage to 98.4\%,  exposing widespread issues such as weak source grounding and repetitive template layouts.
Finally, strong alignment with human expert annotations, achieving $F_1$ scores of 91.3\% and 78.7\% at L1 and L3, respectively, further supports the reliability of our evaluator.

Our contributions are three-fold:
\begin{itemize}
    \item A production-aligned benchmark of 192 full-deck tasks across eight domains, mirroring realistic user intent distributions and diverse capability requirements (Section~\ref{sec:construction}).
    \item An evidence-grounded diagnostic and traceable evaluation providing
    independent capability scores on structural, content, and visual quality axes
    (Section~\ref{sec:evaluation}).
    \item A systematic comparison of twelve configurations, cross-level failure analysis, and evaluator validation through expert annotations and controlled perturbations
    (Section~\ref{sec:experiments}).
\end{itemize}

\begin{figure*}[t]
    \centering
    \includegraphics[width=\textwidth]{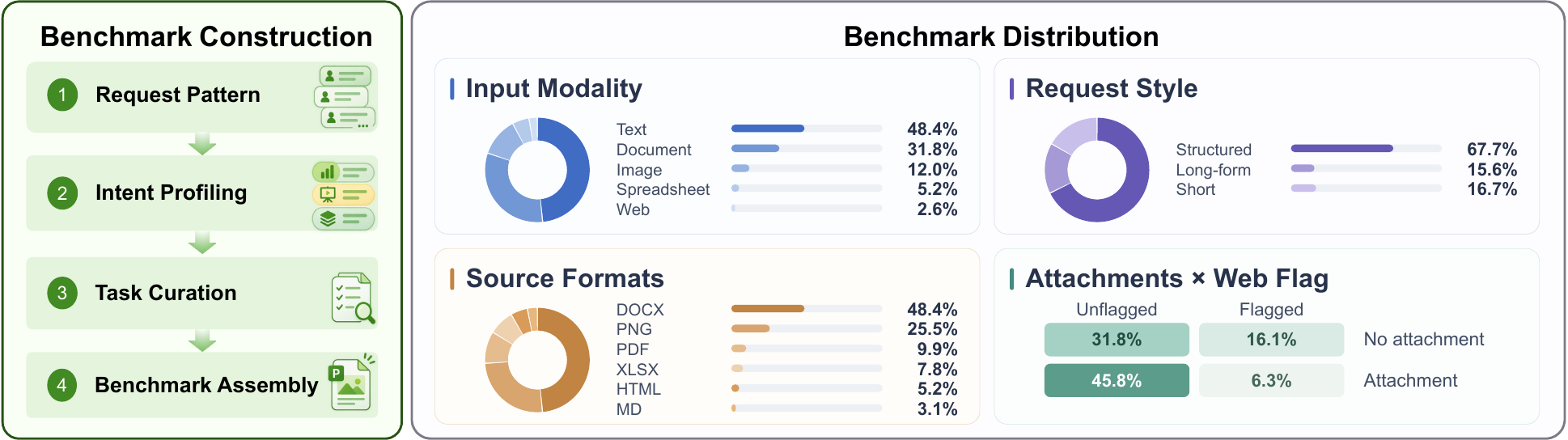}
    \caption{\textbf{\paper construction and distribution.}
   \textbf{Left}: Task curation pipeline, from request pattern identification to the benchmark assembly.
\textbf{Right}: Distributions of input modalities, request styles,
source formats (shares of the 192 attachment files; MD = Markdown), and attachment--web dependencies (Flagged/Unflagged denote web-required vs.\ web-not-required tasks).}
    \label{fig:benchmark-pipeline}
\end{figure*}

\section{Related Work}
\label{sec:related}

\subsection{Presentation Generation and Benchmarks}

Automated presentation generation has advanced from
instruction-driven synthesis in AutoPresent~\cite{ge2025autopresent}
to reference-guided generation in PPTAgent~\cite{zheng2025pptagent}
and narrative-driven organization in ArcDeck~\cite{ozden2026arcdeck}.
Recent benchmarks assess complementary aspects of presentation
quality. SlidesBench~\cite{ge2025autopresent} and
PPTEval (the evaluation framework of PPTAgent~\cite{zheng2025pptagent}) support reference-based
and LLM-based evaluation of content and design.
SlidesGen-Bench~\cite{yang2026slidesgenbench} introduces
computational metrics for aesthetics and editability, while
PresentBench~\cite{chen2026presentbench} employs
material-grounded, instance-specific checklists.
Specialized benchmarks further address academic deck
generation and editing~\cite{jang2026deckbench},
editable visual reconstruction~\cite{wang2026pptbench},
and GUI-based PowerPoint manipulation in the separate, similarly named PPT-Eval~\cite{gandhi2026ppteval}.
Complementing these efforts, \paper aligns benchmark tasks
with real-world production requests and independently assesses
structural, content, and visual quality to identify
capability-specific failure modes.

\subsection{LLM and Evidence-Grounded Evaluation}

Criteria-guided LLM judges such as G-Eval~\cite{liu2023geval}
and Prometheus 2~\cite{kim2024prometheus2} enable structured
quality scoring. FActScore~\cite{min2023factscore},
SAFE~\cite{wei2024safe}, RAGAs~\cite{es2024ragas},
and ARES~\cite{saadfalcon2024ares} provide frameworks
for verifying generated claims against retrieved or
external evidence.
Evaluating presentations, however, requires cross-modal
verification across editable object trees, source documents,
and rendered slides. Visually polished slides may conceal
fabricated numerical claims, while accurate content may
become illegible due to spatial collisions.
\paper integrates these heterogeneous evidence sources
within a multi-level evaluation framework, explicitly
distinguishing unverifiable claims from factual errors
and deduplicating overlapping penalties across levels
to support interpretable capability diagnosis.

\section{Real-World Benchmark Construction}
\label{sec:construction}

\subsection{Task Formulation}
\label{sec:task_formulation}

Each benchmark task is defined as $\mathcal{T}_i=(q_i,\mathcal{S}_i)$, where $q_i$ is a single user request specifying generation requirements and constraints, and $\mathcal{S}_i$ is an optional set of reference materials. Given $\mathcal{T}_i$, a presentation agent $f_\theta$ generates an editable PPTX deck:
\begin{equation}
    \mathcal{P}_i = f_\theta(q_i,\mathcal{S}_i).
\end{equation}
The request specifies requirements such as mandatory sections and target slide counts, while reference materials provide source content for extraction, comparison, or synthesis. For tasks without reference materials, $\mathcal{S}_i=\varnothing$.

\begin{figure*}[t]
    \centering
    \includegraphics[
        width=\textwidth
    ]{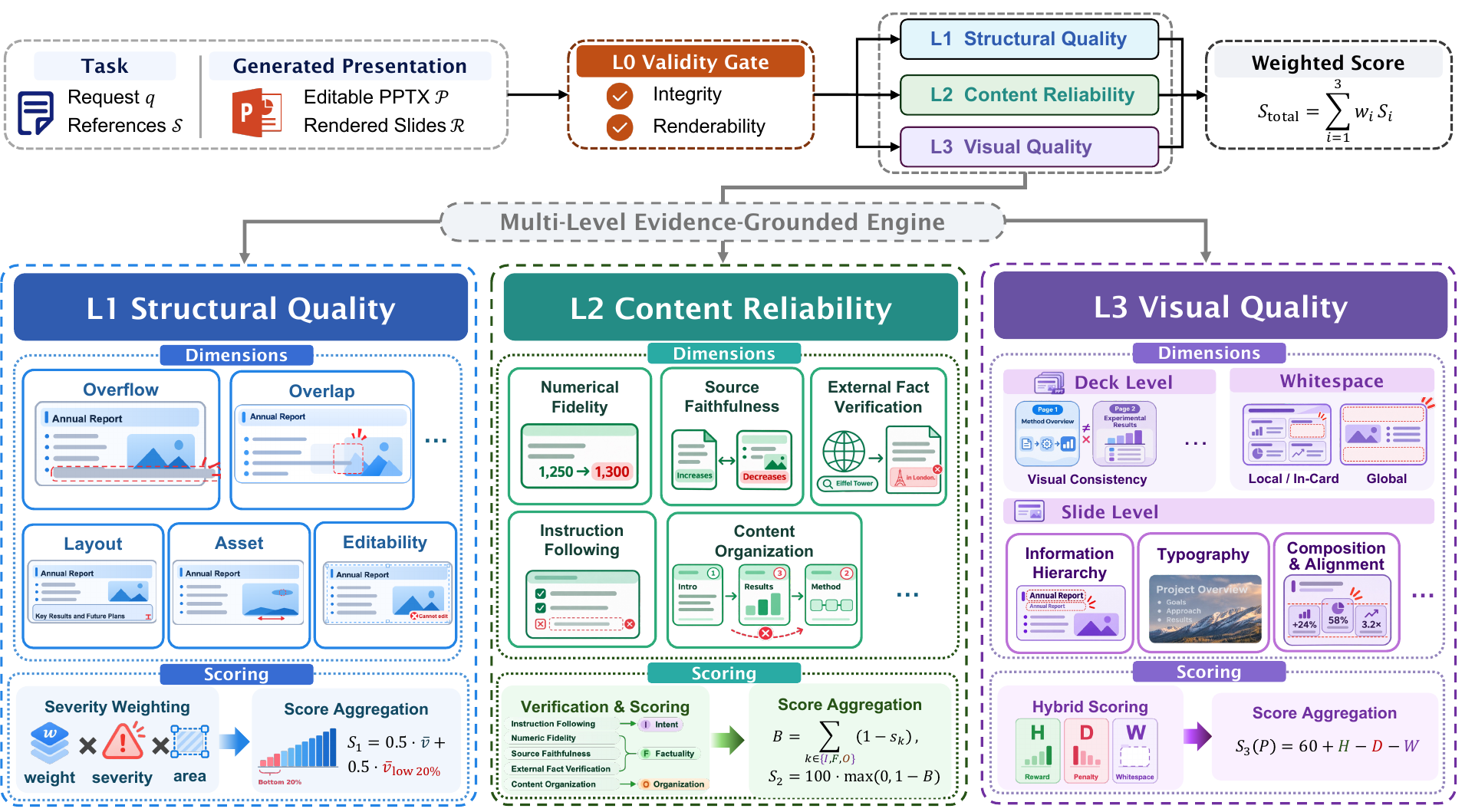}
    \caption{
\textbf{Overview of the multi-level evaluation framework.}
After L0 validity checks, generated presentations are evaluated for structural quality (L1), content reliability (L2), and visual quality (L3), with level-specific diagnostics and scoring aggregated into a weighted overall score.
    }
    \label{fig:evaluation_pipeline}
\end{figure*}

\subsection{Distribution-Grounded Task Curation}
\label{sec:benchmark_curation}

To ground our benchmark in practical usage, we examine real-world presentation requests across application domains, input modalities, and request styles. As illustrated in Figure~\ref{fig:benchmark-pipeline}, our benchmark construction progresses through request pattern identification, intent profiling, task curation, and benchmark assembly, yielding a set of curated presentation tasks.

We first identify representative request patterns from real-world requests. Intent profiling then characterizes their generation objectives, reference materials, and formatting constraints, producing structured intent profiles.

Guided by these profiles, task curation constructs and selects candidate tasks to approximate real-world request distributions while retaining infrequent, challenging cases for broader capability coverage. Diversity constraints reduce redundancy and prevent routine requests from dominating. Finally, automated checks and human review verify task completeness, internal consistency, and executability, yielding the final curated presentation tasks. Curation details are provided in Appendix~\ref{app:benchmark}.

\begin{table}[t]
\centering
\caption{\textbf{Alignment with real-world requests.}
Total variation distance
across topic, input modality, and presentation length.}
\label{tab:distribution_alignment}

\begingroup
\small
\setlength{\tabcolsep}{5pt}
\renewcommand{\arraystretch}{1.15}

\renewcommand{\arraystretch}{1.2}
\begin{tabular*}{\columnwidth}{
    @{\extracolsep{\fill}}
    l c c c c
    @{}
}

Dimension
& Topic
& Modality
& Length
& Average \\

\shline

\textbf{TVD $\downarrow$}
& 0.100
& 0.122
& 0.133
& 0.118 \\

\end{tabular*}

\endgroup
\end{table}

\subsection{Benchmark Composition and Distribution}
\label{sec:benchmark_distribution}

\paragraph{Benchmark Composition.}
The benchmark comprises 192 tasks across eight application
domains, including work reports, training, technical/data,
and marketing, as shown in Figure~\ref{fig:teaser}.
Text and document inputs predominate, accounting for
48.4\% and 31.8\% of tasks, respectively.
Structured requests account for 67.7\%, while long-form
and short instructions provide varying levels of detail.
Over half of the tasks (52.1\%) include reference attachments,
primarily DOCX and PNG, alongside PDF, XLSX, HTML, and Markdown.
As shown in Figure~\ref{fig:benchmark-pipeline}, the attachment
and web requirement matrix identifies 22.4\% of tasks requiring
external web access, with or without local attachments.
This distinction motivates separate evaluation of
source-grounded faithfulness and external factual accuracy. 

\paragraph{Distributional Alignment.}
Figure~\ref{fig:teaser} and
Table~\ref{tab:distribution_alignment} compare the benchmark
with real-world request distributions.
Across topic, input modality, and presentation length,
the arithmetic average total variation distance is 0.118, with
a maximum of 0.133, indicating close alignment with
observed production demand.
Stratified sampling also preserves challenging
less frequent tasks and longer presentations,
supporting fine-grained capability diagnosis.

\section{Multi-Level Evidence-Grounded Evaluation}
\label{sec:evaluation}

\subsection{Evaluation Overview}

As shown in Figure~\ref{fig:evaluation_pipeline},
our evaluator takes four inputs: user request $q$,
reference materials $\mathcal{S}$, editable PPTX
$\mathcal{P}$, and rendered slides $\mathcal{R}$.
Following a file-integrity and rendering gate (L0),
valid decks are independently assessed at three levels:
\textbf{structural quality (L1)},
\textbf{content reliability (L2)}, and
\textbf{visual quality (L3)}.
Each level applies tailored evidence and scoring rules
to produce traceable diagnostic evidence and independent scores
for fine-grained capability diagnosis. Additional details
are provided in Appendix~\ref{app:evaluation}.

\subsection{L1: Structural Quality}
\label{sec:l1}

Even renderable PPTX files may contain spatial defects
that impair usability. L1 performs rule-based checks
across five dimensions: overflow, overlap, layout,
asset integrity, and editability.
Using object geometry, z-order information, and rendered
evidence, L1 localizes defects to specific objects
or slide regions.
Penalties reflect defect type, severity, and affected
area. Object-level deduplication merges redundant detections,
while diminishing-return scaling limits repeated penalties.
Let $p_j$ denote the adjusted cumulative penalty for
slide $j$, whose structural score is
\begin{equation}
v_j =
\begin{cases}
0, & \text{critical slide failure},\\
100-\min(p_j,80), & \text{otherwise}.
\end{cases}
\label{eq:l1_slide_score}
\end{equation}

To preserve sensitivity to severe local failures,
we adopt \emph{worst-slide-aware aggregation}:
\begin{equation}
S_1(\mathcal{P}) =
\frac{1}{2}\left(
\bar{v}_{\mathrm{all}}+
\bar{v}_{\mathrm{low}\,20\%}
\right),
\label{eq:l1_score}
\end{equation}
where $\bar{v}_{\mathrm{all}}$ is the deck-wide mean and
$\bar{v}_{\mathrm{low}\,20\%}$ averages the
lowest-scoring 20\% of slides, including at least one.
This balances overall quality and local defect sensitivity.

\subsection{L2: Content Reliability}
\label{sec:l2}

Well-structured slides may misrepresent sources or
violate user requirements. L2 integrates instructions,
reference documents, slide text, and rendered images
through five verification modules covering three dimensions:
\textbf{intent satisfaction ($I$)},
\textbf{factuality ($F$)}, and
\textbf{content organization ($O$)}.

\emph{Intent satisfaction} decomposes instructions into
verifiable requirements with priority-aware weights.
\emph{Factuality} combines numerical fidelity, source
faithfulness, and external verification, distinguishing
confirmed errors from unverifiable claims.
\emph{Content organization} assesses redundancy,
narrative coherence, and cross-slide consistency.

We combine applicable dimensions
$\mathcal{K}_{\mathcal{P}}\subseteq\{I,F,O\}$ through a
\emph{shared penalty budget}.
Given normalized scores $s_k\in[0,1]$,
\begin{equation}
S_2(\mathcal{P}) =
100\max\left(
0,\;1-\sum_{k\in\mathcal{K}_{\mathcal{P}}}(1-s_k)
\right).
\label{eq:l2_score}
\end{equation}
This prevents strong performance in one dimension
from masking deficiencies in another. Inapplicable
modules incur neither penalties nor rewards.

\subsection{L3: Visual Quality}
\label{sec:l3}

Structurally sound and factually accurate decks
may still communicate poorly. L3 combines a
\emph{role-aware multimodal judge} with independent
whitespace detection at slide and deck levels.

At the slide level, seven dimensions assess theme adaptation,
composition and alignment, information hierarchy,
color harmony, template dependence, visual expression,
and typography. Role-aware evaluation distinguishes
intentional minimalism from ineffective layouts.
At the deck level, three dimensions assess narrative
flow, visual consistency, and audience fit.

L3 employs \emph{evidence-grounded hybrid scoring}
rather than direct scalar ratings.
The judge extracts positive and negative design evidence
with bounding regions, rationales, and impact scopes,
converting verified evidence into rewards or
severity-scaled penalties.
A separate detector identifies excessive local and
global whitespace while exempting intentional spacing.
With a $60$-point baseline, L3 is
\begin{equation}
S_3(\mathcal{P})=60+H(\mathcal{P})-D(\mathcal{P})-W(\mathcal{P}),
\label{eq:l3_score}
\end{equation}
where $H(\mathcal{P})$ denotes design rewards, $D(\mathcal{P})$ visual
defect penalties, and $W(\mathcal{P})$ excessive whitespace
penalties. This enables fine-grained visual diagnosis.

\subsection{Evidence-Grounded Scoring and Aggregation}
\label{sec:aggregation}

Evidence traceability, penalty deduplication, and
evaluation completeness safeguard all levels.
Each finding links score deductions to specific
PPTX objects, textual claims, or visual regions,
while redundant detections are merged.

Cross-level deduplication is particularly important
between L1 and L3. Overlaps penalized by L1 are
exempt from equivalent L3 deductions, while distinct
visual consequences, such as disrupted information
hierarchy, remain independently penalized.
Inapplicable sub-checks are excluded, while incomplete
mandatory evaluations invalidate the run.
For fully evaluated decks, the overall score is
\begin{equation}
S_{\mathrm{total}}(\mathcal{P}) =
\sum_{i=1}^{3} w_i S_i(\mathcal{P}),
\label{eq:overall_score}
\end{equation}
where $w_i$ denotes the weight of each level.
The total score enables overall comparison, while
individual scores $(S_1,S_2,S_3)$ and traceable diagnostics
support fine-grained capability diagnosis.

\begin{table*}[t]
\centering
\caption{\textbf{Main benchmark results across twelve agent
configurations on 192 tasks.}
Higher is better for L0 Pass, L1--L3, and Overall;
lower is better for Cost (USD per task).
Overall is the weighted combination of L1--L3 and does not include Cost.
The best value in each column is highlighted in \textbf{bold}.
GPT models run in Codex CLI and Opus/Sonnet in Claude Code, all at medium
reasoning effort; the other models run in OpenCode at high effort, except
GLM-5.3-Flash and Kimi-K3 (max) and Qwen3.7-Plus (native thinking mode);
DS = DeepSeek, DS-V4.1-Flash = DeepSeek-V4.1-Flash-1017, Opus/Sonnet 5.5 = Claude Opus 5.5 / Sonnet 5.5.}
\label{tab:main_results}

\begingroup
\small
\setlength{\tabcolsep}{4.52pt}
\renewcommand{\arraystretch}{1.2}
\begin{tabular}{l c c c c c | c}

Model
& L0 Pass (\%) $\uparrow$
& L1 Structural Quality $\uparrow$
& L2 Content Reliability $\uparrow$
& L3 Visual Quality $\uparrow$
& Overall $\uparrow$
& Cost (\$) $\downarrow$ \\

\shline

GPT-6.1-Sol
& \textbf{100.00}
& 96.74
& \textbf{92.17}
& 63.70
& 83.81
& 0.69 \\

GPT-6-Astra
& \textbf{100.00}
& 95.93
& 91.60
& 65.10
& 83.84
& 4.28 \\

GPT-5.6-Luna
& 72.40
& 61.13
& 61.75
& 36.39
& 52.66
& 0.27 \\

Opus 5.5
& \textbf{100.00}
& \textbf{98.71}
& 90.27
& 64.38
& \textbf{84.16}
& 2.07 \\

Sonnet 5.5
& \textbf{100.00}
& 97.53
& 87.85
& 55.37
& 79.87
& 0.39 \\

Hy4
& \textbf{100.00}
& 94.99
& 89.26
& 63.69
& 82.32
& 1.14 \\

DS-V4.1-Flash
& \textbf{100.00}
& 95.68
& 84.49
& \textbf{65.52}
& 81.77
& 0.96 \\

Hy4-Flash
& 99.48
& 93.87
& 86.35
& 58.15
& 79.11
& \textbf{0.04} \\

DS-V4-Pro
& 97.40
& 88.45
& 82.40
& 43.17
& 70.79
& 0.16 \\

GLM-5.3-Flash
& 97.92
& 86.24
& 80.06
& 54.42
& 73.25
& 0.09 \\

Qwen3.7-Plus
& 99.48
& 92.19
& 82.45
& 39.66
& 70.88
& 0.15 \\

Kimi-K3
& 97.92
& 94.40
& 84.68
& 54.00
& 77.35
& 1.04 \\

\end{tabular}

\endgroup
\end{table*}

\section{Experiments}
\label{sec:experiments}

\subsection{Experimental Setup}
\label{sec:setup}

\paragraph{Evaluated Configurations.}
We evaluate twelve frontier agent configurations spanning
GPT-5.6/6/6.1~\cite{openai2026gpt56,openai2026gpt6},
Claude Opus 5.5 and Sonnet 5.5~\cite{anthropic2026claude55},
Hy4 and Hy4-Flash~\cite{tencent2026hy4,tencent2026hy4flash},
DeepSeek-V4/V4.1~\cite{deepseek2026v4,deepseek2026v41flash1017},
GLM-5.3~\cite{zai2026glm53},
Qwen3.7~\cite{qwen2026qwen37}, and
Kimi-K3~\cite{moonshot2026kimik3},
deployed across three agent harnesses:
Codex CLI~\cite{openai2026codex},
Claude Code~\cite{anthropic2026claudecode},
and OpenCode~\cite{opencode2026}.
Table~\ref{tab:main_results} specifies the harness and reasoning effort for each configuration.
Reasoning effort is set to \emph{medium}, \emph{high},
or \emph{max}. Since Qwen3.7-Plus has no publicly
specified effort tiers, it uses native thinking mode.

\paragraph{Generation and Evaluation.}
All configurations execute the same 192 tasks, with
their reference attachments if any, under identical sandbox environments
and tool permissions, producing editable PPTX decks.
L0 checks file integrity and renderability, while L1
assesses structural quality through LibreOffice rendering
and object-tree inspection.
L2 assesses content reliability using the base DeepSeek-V4.1-Flash~\cite{deepseek2026v41flash} (distinct from the later evaluated release DeepSeek-V4.1-Flash-1017~\cite{deepseek2026v41flash1017}) as the judge, and L3 assesses visual quality using Gemini-3.1-Pro-Preview~\cite{google2026gemini31pro} (outside the twelve evaluated configurations) for slide- and deck-level visual assessment (see Appendix~\ref{sec:app_eval_pipeline} for judge independence).

\paragraph{Metrics and Analysis Units.}
Following Section~\ref{sec:evaluation}, we report
\textbf{L0 Pass}, level scores \textbf{L1}--\textbf{L3},
and the weighted \textbf{Overall} score across 192 tasks,
with $(w_1,w_2,w_3)=(0.35,0.30,0.35)$.
Decks failing L0 receive zero scores for L1--L3
and Overall in benchmark-wide averages.
Mean generation cost (\textbf{Cost}) is reported in USD
per task based on API usage logs.
For failure analysis, \emph{taxonomy counts} record
total defect instances for L1 and L3, whereas L2 counts affected deck--category pairs, with each deck counted at most once per exhibited category.
\emph{Prevalence} measures the percentage of evaluated decks with at
least one finding in a category.
Additional experimental details
are provided in Appendices~\ref{app:implementation} and~\ref{app:additional}.

\subsection{Main Benchmark Results}
\label{sec:main_results}

\paragraph{Overall Performance.}
Table~\ref{tab:main_results} summarizes evaluation results across
twelve configurations on 192 tasks.
Six systems achieve a 100\% L0 Pass rate, and all except
GPT-5.6-Luna exceed 97\%, showing that generating syntactically
valid PPTX files has largely become a solved baseline.
Consequently, file validity no longer provides sufficient discrimination of presentation
quality, as valid containers routinely harbor severe layout
collisions, factual inaccuracies, or monotonous designs.
At the aggregate level, Opus 5.5 leads the Overall
rankings at 84.16, separated from GPT-6-Astra and GPT-6.1-Sol
by less than 0.4 points (Table~\ref{tab:main_results}),
followed by Hy4 (82.32) and DeepSeek-V4.1-Flash-1017 (81.77).
Rather than indicating uniform excellence, however, the tight clustering of aggregate scores masks substantial differences in capability profiles across structural, content, and visual quality.

\paragraph{Capability Profiles.}
Decomposing performance across L1--L3
(Table~\ref{tab:main_results}) reveals
distinct capability profiles masked by aggregate scores.
Opus 5.5 leads in structural quality,
GPT-6.1-Sol in content reliability, and
DeepSeek-V4.1-Flash-1017 in visual quality,
indicating that no single configuration dominates across all three dimensions.
Rankings also reverse across levels.
Qwen3.7-Plus outperforms GLM-5.3-Flash on L1 and L2
but trails by nearly 15 points on L3, resulting
in a lower Overall score.
Even among systems with perfect L0 Pass rates,
L3 scores differ by over 10 points.
These disparities show that strength at one level does not necessarily transfer to others, motivating multi-level evaluation to expose capability-specific bottlenecks that aggregate scores can obscure.

\begin{figure*}[t]
  \centering
  \includegraphics[width=\textwidth]{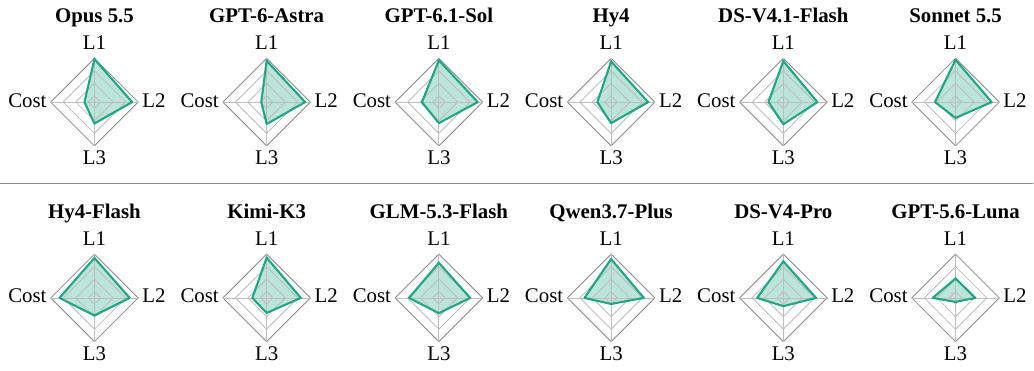}
  \caption{\textbf{Capability and cost profiles of the twelve agent configurations.}
Each radar shows the L1 (structural quality), L2 (content reliability), and L3 (visual quality)
scores on a 30--100 scale (rings at 40, 60, 80, and 100), and the cost per task on an inverted logarithmic scale
(\$10 at the center, \$0.01 at the outer ring), so that farther from the center is better on every axis.
L0 is omitted because it is near saturation for most configurations.
Configurations are ordered by Overall score.}
  \label{fig:ranking-panels}
\end{figure*}

\paragraph{Cost Efficiency.}
Excluding evaluation overhead, generation cost does not scale
monotonically with quality (Table~\ref{tab:main_results}).
GPT-6.1-Sol achieves nearly identical Overall quality
to GPT-6-Astra at less than one-sixth the cost
(\$0.69 vs.\ \$4.28 per task).
At the lower end of expenditure, Hy4-Flash delivers
79.11 Overall at \$0.04 per task, while
Sonnet 5.5 (\$0.39) and GLM-5.3-Flash (\$0.09)
offer additional cost-conscious trade-offs.
These results show that higher expenditure does
not necessarily translate into better presentation quality.
Combined with the distinct capability profiles above,
they further show that cost efficiency is dimension-dependent:
a configuration that is cost-effective overall may not be the
best choice when structural, content, or visual quality is prioritized.
The multi-level scores therefore enable selection
under different cost--quality requirements.

\paragraph{Capability--Cost Profiles.}
Figure~\ref{fig:ranking-panels} places the three quality levels and cost on common axes,
so that the shape of each polygon summarizes a configuration.
One pattern is shared by all twelve: L3 is the shortest quality axis, with no configuration
exceeding 65.52, which makes visual quality the common bottleneck.
Beyond this, the shapes fall into three groups.
Opus 5.5 and GPT-6-Astra reach far along L1--L3 but collapse on the cost axis
(\$2.07 and \$4.28 per task).
GPT-6.1-Sol, Hy4, and DeepSeek-V4.1-Flash-1017 retain nearly the same quality extent
at \$0.69--\$1.14, yielding the most balanced high-quality profiles.
At the low-cost end, Hy4-Flash is the only configuration that extends on all four axes,
whereas GLM-5.3-Flash, DeepSeek-V4-Pro, and Qwen3.7-Plus are similarly inexpensive
(\$0.09--\$0.16) but recede on L3 (39.66--54.42).
Two profiles are dominated rather than specialized:
Kimi-K3 costs \$1.04 yet is exceeded by Hy4-Flash on both L2 and L3,
and GPT-5.6-Luna is small on every quality axis despite a moderate cost of \$0.27.

\subsection{Failure Profiles}
\label{sec:failure_analysis}

\begin{figure*}[t]
  \centering
  \includegraphics[width=\textwidth]{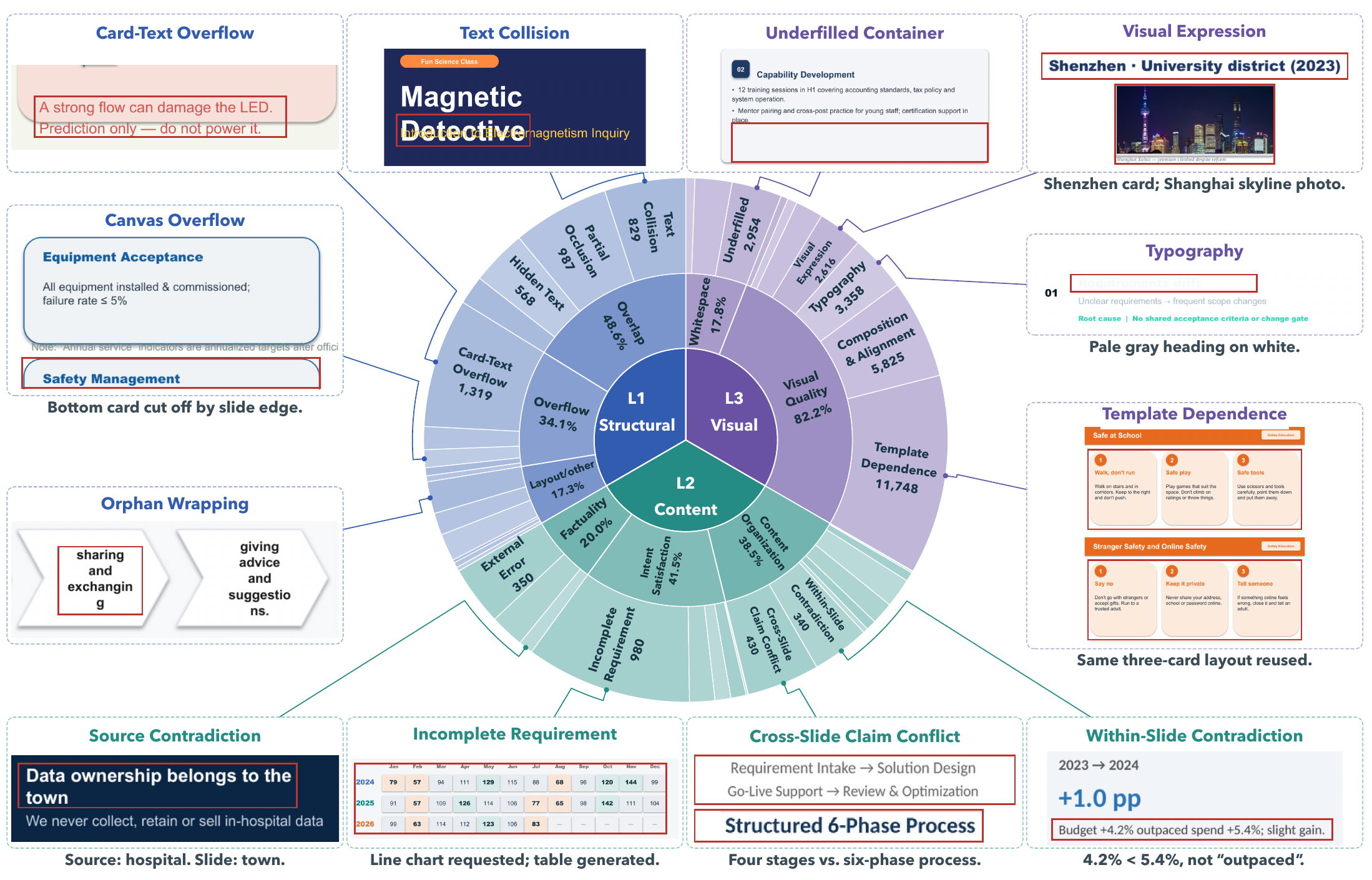}
  \caption{\textbf{Failure profiles across evaluation levels.}
Hierarchical distributions of structural (L1), content (L2),
and visual (L3) defects, with representative failure cases
illustrating common issues at each level.
More failure cases can be found in Appendix~\ref{app:case_analysis}.
    }
  \label{fig:failure-analysis}
  \vspace{-0.2cm}
\end{figure*}

We first examine the dominant failure modes at each evaluation level, then compare their prevalence across configurations to distinguish shared limitations from configuration-specific weaknesses.
Figure~\ref{fig:failure-analysis} highlights key structural, content, and visual bottlenecks across L1--L3.

\paragraph{L1: Structural Quality.}
Geometric defects are concentrated in overlap (48.6\%) and overflow (34.1\%), which together constitute 82.7\% of L1 defects.
Prevalent errors include card-text overflow (1,319), partial occlusion (987), and text collisions (829).
Although agents reliably synthesize valid PPTX files, they still struggle to fit variable-length text within rigid spatial containers.
As file validity nears saturation, precise coordinate control and adaptive layout planning emerge as the primary structural challenges.

\paragraph{L2: Content Reliability.}
Confirmed content defects primarily involve intent
satisfaction (41.5\%) and content organization
issues (38.5\%), while factuality accounts
for 20.0\%.
Typical failures include incomplete semantic or
visual requirements (980 decks), cross-slide claim conflicts (430), and
within-slide contradictions (340).
These results show that content reliability extends beyond factual correctness: agents frequently fail to fully satisfy user intent or maintain coherent information across a full deck.

\paragraph{L3: Visual Quality.}
Visual defects primarily concern visual-judge findings
(82.2\%), with whitespace issues accounting for
the remaining 17.8\%.
Template dependence is particularly
prevalent (11,748 issues), followed by composition
and alignment issues (5,825), alongside typography
and visual expression defects.
Agents often reuse
generic ``title-and-bullet'' layouts rather than
adapting visual organization to communicative goals,
resulting in monotonous designs and underdeveloped
content presentation.
Thus, presentations that satisfy structural and content requirements may still fall short in higher-order visual communication.

\begin{figure}[t]
  \centering
  \includegraphics[width=\columnwidth]{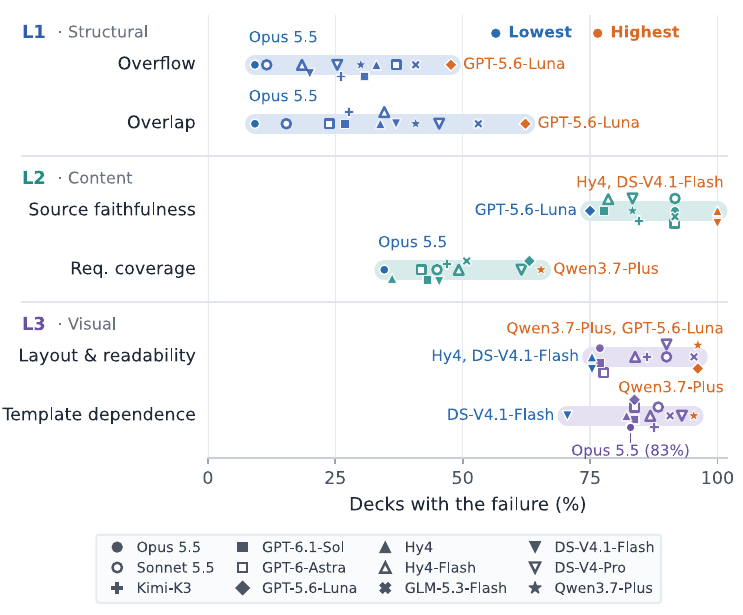}
\caption{\textbf{Shared and configuration-specific failure patterns.}
Deck-level failure rates across twelve configurations on the 130 tasks where all configurations pass L0 (1,560 decks). Bars: min--max range; labels: extremes.
See Figure~\ref{fig:app_model_failure_heatmap} for full rates.}
  \label{fig:model-failure-compact}
  \vspace{-0.2cm}
\end{figure}

\paragraph{Shared and Configuration-Specific Failures.}
While aggregate failure distributions reveal the dominant quality issues, they do not show whether these weaknesses are shared across agents or concentrated in particular configurations.
We therefore examine the deck-level prevalence of six representative failure types across twelve configurations in Figure~\ref{fig:model-failure-compact}.
Structural failures (L1) exhibit substantial variation: overflow rates range from 9--48\% and overlap rates from 9--62\%, indicating marked differences in layout control among agents.
In contrast, source-faithfulness issues (75--100\%), layout and readability defects (75--96\%), and template-dependence issues (71--95\%) remain prevalent across all configurations, suggesting shared challenges in content grounding and visual design.
Notably, Opus 5.5 achieves only 9\% failure rates for both overflow and overlap, yet retains an 83\% template-dependence failure rate, showing that structural reliability does not necessarily translate into stronger visual design.
Overall, structural failures are more configuration-dependent, whereas content-grounding and visual-design failures remain persistent across configurations, revealing shared bottlenecks even among stronger agents.

\subsection{Diagnostic Coverage}
\label{sec:diagnostic_coverage}

\paragraph{Progressively Deeper Quality Assessment.}
The three evaluation levels examine increasingly context-dependent aspects of presentation quality.
While all levels independently evaluate every valid deck, we examine whether decks with no failures detected at earlier levels can still exhibit failures at subsequent levels.

\begin{figure}[t]
  \centering
  \includegraphics[width=\columnwidth]{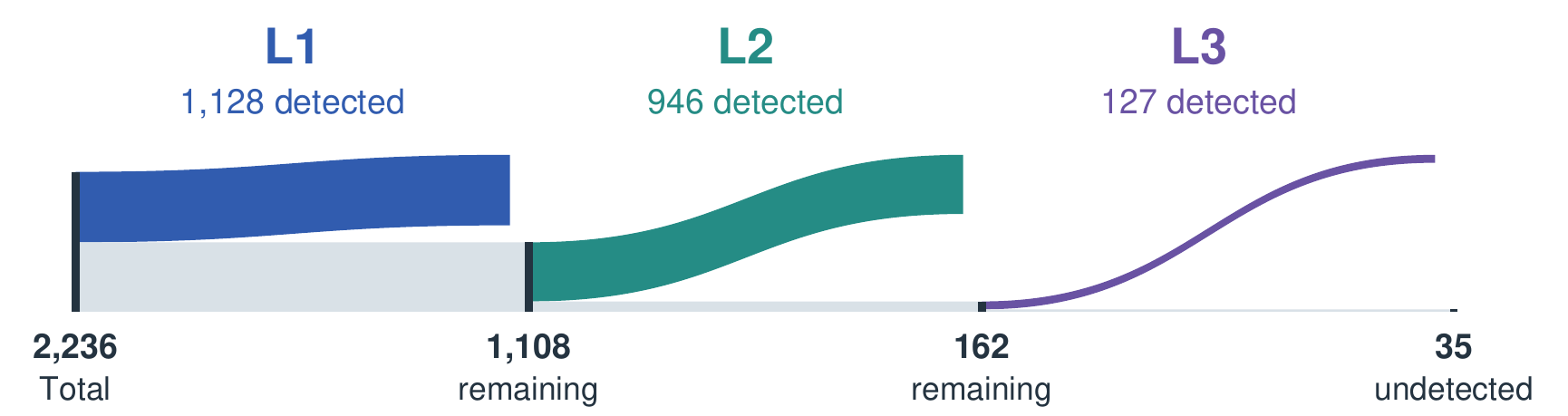}
\caption{
\textbf{Incremental diagnostic coverage across 2,236 valid decks.}
Colored branches represent decks newly flagged at each level, while gray flows indicate those remaining unflagged.
Note that all levels independently evaluate every valid deck.
}
\label{fig:diagnostic-coverage}
\vspace{-0.2cm}
\end{figure}

Figure~\ref{fig:diagnostic-coverage} illustrates the diagnostic progression across 2,236 valid decks.
L1 flags 1,128 decks (50.4\%), leaving 1,108 without structural issues flagged.
Among these, L2 further identifies content-related issues in 946 decks (85.4\%), leaving 162 without issues flagged by either level.
L3 flags another 127 of these remaining decks (78.4\%) for visual quality issues.
Ultimately, only 35 decks remain unflagged across all three levels, corresponding to a cumulative flagged-deck rate of 98.4\%.

\paragraph{Complementary Diagnostic Value.}
The high conditional flag rates demonstrate that passing structural checks does not guarantee content reliability.
Similarly, passing both structural and content checks cannot ensure visual quality.
Together, these results highlight the complementary roles of structural, content, and visual evaluation in uncovering quality issues that earlier levels do not capture.

\begin{table}[t]
\centering
\caption{\textbf{Multi-level evaluator validation.}
(a) L1/L3 defect detection.
(b) L2 controlled tests.
(c) Score--human ranking agreement.
}
\label{tab:human_alignment}

\begingroup
\footnotesize
\renewcommand{\arraystretch}{1.15}
\setlength{\tabcolsep}{2pt}

\renewcommand{\arraystretch}{1.2}
\begin{tabular*}{\columnwidth}{
    @{\extracolsep{\fill}}
    l c c c c c
    @{}
}

\multicolumn{6}{@{}l}{
    \textbf{(a) L1/L3 defect detection}
} \\

\hline

Level
& Samples
& Gold
& Precision $\uparrow$
& Recall $\uparrow$
& $F_1$ $\uparrow$ \\

\shline

L1 Structural
& 500s
& 614
& 94.9
& 87.9
& 91.3 \\

L3 Visual
& 1,000s+30d
& 1,466
& 81.6
& 76.0
& 78.7 \\

\end{tabular*}

\vspace{5pt}

\renewcommand{\arraystretch}{1.2}
\begin{tabular*}{\columnwidth}{
    @{\extracolsep{\fill}}
    l c l c
    @{}
}

\multicolumn{4}{@{}l}{
    \textbf{(b) L2 controlled tests}
} \\

\hline

Test
& Pairs
& Metric
& Rate (\%) $\uparrow$ \\

\shline

Perturbation
& 80
& Error detection
& 82.5 \\

Cross-judge
& 80
& Direction agreement
& 85.0 \\

\end{tabular*}

\vspace{5pt}

\renewcommand{\arraystretch}{1.2}
\begin{tabular*}{\columnwidth}{
    @{\extracolsep{\fill}}
    l c c
    @{}
}

\multicolumn{3}{@{}l}{
    \textbf{(c) Score--human ranking agreement}
} \\

\hline

Samples
& Spearman $\rho$ $\uparrow$
& Kendall $\tau_b$ $\uparrow$ \\

\shline

120d
& 0.782
& 0.603 \\

\end{tabular*}

\vspace{4pt}

\parbox{\columnwidth}{
    \raggedright
    \emph{Note:} s = slides; d = decks.
    Gold counts annotated defects for L1. For L3, it sums
    1,066 annotated visual-judge defects (600 slides and 30 decks)
    and 400 whitespace-validation slides.
}

\endgroup
\vspace{-0.3cm}
\end{table}

\subsection{Alignment with Human Judgments}
\label{sec:human_alignment}
Table~\ref{tab:human_alignment} summarizes evaluator
validation through expert annotations, controlled
error injections, and human ranking comparisons.
For evaluator validation, three design experts audit predictions and annotate
missed defects in L1 structural checks and L3 visual
judgments.
For L2, we inject factual, numerical, and logical
corruptions into clean decks to assess error detection
and scoring direction agreement with GPT-6-Astra
on paired samples.
We further examine correlations between overall
evaluator scores and human rankings on 120 decks.

The results demonstrate strong evaluator reliability across
the complementary validation protocols.
L1 structural checks achieve an $F_1$ score of
91.3\%, while L3 visual judgments reach 78.7\%,
indicating reliable defect detection against
expert annotations.
On L2 tests, our evaluator detects 82.5\% of
injected errors and achieves 85.0\% scoring
direction agreement with GPT-6-Astra.
Finally, overall scores show strong agreement with
human deck rankings, achieving a Spearman
$\rho$ of 0.782,
supporting the validity of the aggregate benchmark score as a proxy for human-assessed presentation quality.

\section{Conclusion}
\label{sec:conclusion}

We introduce \paper, a production-aligned benchmark for full-deck presentation generation that evaluates structural quality, content reliability, and visual quality through an evidence-grounded hierarchy. Benchmarking twelve frontier agent configurations reveals distinct capability profiles and cross-level ranking reversals, as semantic and aesthetic flaws persist even when structural checks pass. Human expert audits validate the reliability of our multi-level evaluator.
We hope \paper guides presentation agents beyond producing valid files toward delivering accurate, well-designed presentations.
\paper marks a first step toward \textbf{DeskEval}'s broader goal of evaluating AI workflows across productivity applications. Future work will investigate how its principles can transfer to a broader range of documents, spreadsheets, web artifacts, and multi-application workflows.

\section*{Contributors}

\noindent
Jiaxin~Hong$^{1*}$, Jian~Hu$^{1*}$, Kehan~Wang$^{1*}$, Yanpei~Guo$^{1*}$, Xinhao~Zhong$^{1*}$, Qianyu~Li$^{1*}$, Mengxuan~Wu$^{1}$, Chonghua~Liao$^{1}$, Hao~Tan$^{1}$, Yinsong~Liu$^{1}$, Yunfei~Wu$^{1}$, Ziheng~Qin$^{2}$, Yuhang~Jiang$^{1}$, Xuanlei~Zhao$^{2}$, Haiyang~Guo$^{1}$, Wanbo~Zhang$^{1}$, Zichang~Tan$^{2}$, Mingjia~Shi$^{3}$, Jason~Li$^{4}$,  Zheng~Zhu$^{5}$, Shangchen~Zhou$^{6}$, \mbox{Kaijing}~Chen$^{1}$, Mingcai~Jiang$^{1}$, Xiao~Xiao$^{1}$, Weijie~Chen$^{1}$, Zihan~Xu$^{1}$, Ke~Li$^{1}$, Yongxiang~Hua$^{1}$, Zhixiang~Wei$^{1}$, Xin~Li$^{1}$, Xing~Sun$^{1}$, Junyuan~Hong$^{2}$, Yixiao~Chen$^{1}$, Qiang~Lin$^{1}$, Huazhe~Xu$^{5}$, Atlas~Wang$^{7}$, Haoyu~Cao$^{1*\dagger}$, Ruicheng~Feng$^{1*\dagger}$, Kai~Wang$^{1*\dagger}$

\vspace{4pt}
\noindent
{\footnotesize\color{black}%
$^{1}$Tencent \textperiodcentered{} $^{2}$NUS \textperiodcentered{} $^{3}$University of Virginia \textperiodcentered{} $^{4}$NTU \textperiodcentered{} $^{5}$Tsinghua University\\
$^{6}$Imperial College London \textperiodcentered{} $^{7}$University of Texas at Austin}

\vspace{3pt}
\noindent
{\footnotesize\color{black}%
$^{*}$Core contribution. \quad $^{\dagger}$Corresponding authors.}

{
    \small
    \bibliographystyle{ieeenat_fullname}
    \bibliography{main}

\begin{thebibliography}{39}
\providecommand{\natexlab}[1]{#1}
\providecommand{\url}[1]{\texttt{#1}}
\expandafter\ifx\csname urlstyle\endcsname\relax
  \providecommand{\doi}[1]{doi: #1}\else
  \providecommand{\doi}{doi: \begingroup \urlstyle{rm}\Url}\fi

\bibitem[{Alibaba Cloud}(2026)]{qwen2026qwen37}
{Alibaba Cloud}.
\newblock {Alibaba Cloud Model Studio}: {Qwen3.7-Plus}.
\newblock Alibaba Cloud Documentation, 2026.

\bibitem[{Anthropic}(2026{\natexlab{a}})]{anthropic2026claude55}
{Anthropic}.
\newblock Models overview.
\newblock Claude Platform Documentation, 2026{\natexlab{a}}.

\bibitem[{Anthropic}(2026{\natexlab{b}})]{anthropic2026claudecode}
{Anthropic}.
\newblock {Claude Code}: Overview.
\newblock Claude Code Documentation, 2026{\natexlab{b}}.

\bibitem[Chen et~al.(2026)Chen, Zhu, Li, Wang, Yang, and Guo]{chen2026presentbench}
Xin-Sheng Chen, Jiayu Zhu, Pei-lin Li, Hanzheng Wang, Shuojin Yang, and Meng-Hao Guo.
\newblock {PresentBench}: A fine-grained rubric-based benchmark for slide generation.
\newblock \emph{arXiv preprint arXiv:2603.07244}, 2026.

\bibitem[Chen et~al.(2025)Chen, Yuan, Zhang, Zheng, Liu, Ni, Hao, Mao, and Zhang]{chen2025sheetagent}
Yibin Chen, Yifu Yuan, Zeyu Zhang, Yan Zheng, Jinyi Liu, Fei Ni, Jianye Hao, Hangyu Mao, and Fuzheng Zhang.
\newblock {SheetAgent}: Towards a generalist agent for spreadsheet reasoning and manipulation via large language models.
\newblock In \emph{WWW}, 2025.

\bibitem[{DeepSeek-AI}(2026)]{deepseek2026v41flash1017}
{DeepSeek-AI}.
\newblock {DeepSeek-V4.1-Flash-1017}: Wish-driven programming made real.
\newblock DeepSeek API Release Notes, 2026.

\bibitem[{DeepSeek-AI} et~al.(2026{\natexlab{a}})]{deepseek2026v4}
{DeepSeek-AI} et~al.
\newblock {DeepSeek-V4}: Towards highly efficient million-token context intelligence.
\newblock \emph{arXiv preprint arXiv:2606.19348}, 2026{\natexlab{a}}.

\bibitem[{DeepSeek-AI} et~al.(2026{\natexlab{b}})]{deepseek2026v41flash}
{DeepSeek-AI} et~al.
\newblock {DeepSeek-V4.1-Flash}: Pushing the limits of {KV} cache compression.
\newblock \emph{arXiv preprint arXiv:2609.19969}, 2026{\natexlab{b}}.

\bibitem[Drouin et~al.(2024)Drouin, Gasse, Caccia, Laradji, Del~Verme, Marty, Vazquez, Chapados, and Lacoste]{drouin2024workarena}
Alexandre Drouin, Maxime Gasse, Massimo Caccia, Issam~H. Laradji, Manuel Del~Verme, Tom Marty, David Vazquez, Nicolas Chapados, and Alexandre Lacoste.
\newblock {WorkArena}: How capable are web agents at solving common knowledge work tasks?
\newblock In \emph{ICML}, 2024.

\bibitem[Es et~al.(2024)Es, James, Espinosa~Anke, and Schockaert]{es2024ragas}
Shahul Es, Jithin James, Luis Espinosa~Anke, and Steven Schockaert.
\newblock {RAGAs}: Automated evaluation of retrieval augmented generation.
\newblock In \emph{EACL}, 2024.

\bibitem[Gandhi et~al.(2026)Gandhi, Suryanarayanan, Anwar, Shaik, Desai, Nguyen, Raza, Chowdhary, and Neubig]{gandhi2026ppteval}
Apurva Gandhi, Vishwas Suryanarayanan, Raja~Hasnain Anwar, Firoz Shaik, Shubhang Desai, Thong~Q. Nguyen, Muhammad~Taqi Raza, Vishal Chowdhary, and Graham Neubig.
\newblock {PPT-Eval}: A benchmark for computer-use agents on {PowerPoint} tasks.
\newblock In \emph{ICML}, 2026.

\bibitem[Ge et~al.(2025)Ge, Wang, Zhou, Peng, Subramanian, Tan, Sap, Suhr, Fried, Neubig, and Darrell]{ge2025autopresent}
Jiaxin Ge, Zora~Zhiruo Wang, Xuhui Zhou, Yi-Hao Peng, Sanjay Subramanian, Qinyue Tan, Maarten Sap, Alane Suhr, Daniel Fried, Graham Neubig, and Trevor Darrell.
\newblock {AutoPresent}: Designing structured visuals from scratch.
\newblock In \emph{CVPR}, 2025.

\bibitem[{Google}(2026)]{google2026gemini31pro}
{Google}.
\newblock {Gemini 3.1 Pro Preview}.
\newblock Gemini API Documentation, 2026.

\bibitem[Jang et~al.(2026)Jang, Heisler, Xing, Li, Wang, Xiong, Zhang, and Fan]{jang2026deckbench}
Daesik Jang, Morgan~Lindsay Heisler, Linzi Xing, Yifei Li, Edward Wang, Ying Xiong, Yong Zhang, and Zhenan Fan.
\newblock {DECKBench}: Benchmarking multi-agent frameworks for academic slide generation and editing.
\newblock \emph{arXiv preprint arXiv:2602.13318}, 2026.

\bibitem[Kim et~al.(2024)Kim, Suk, Longpre, Lin, Shin, Welleck, Neubig, Lee, Lee, and Seo]{kim2024prometheus2}
Seungone Kim, Juyoung Suk, Shayne Longpre, Bill~Yuchen Lin, Jamin Shin, Sean Welleck, Graham Neubig, Moontae Lee, Kyungjae Lee, and Minjoon Seo.
\newblock Prometheus 2: An open source language model specialized in evaluating other language models.
\newblock In \emph{EMNLP}, 2024.

\bibitem[{Kimi Team} et~al.(2026)]{moonshot2026kimik3}
{Kimi Team} et~al.
\newblock {Kimi K3}: Open frontier intelligence.
\newblock \emph{arXiv preprint arXiv:2607.24653}, 2026.

\bibitem[Liang et~al.(2025)Liang, Kumar, Bajpai, Gulwani, Le, Parnin, Radhakrishna, Tiwari, Murphy-Hill, and Soares]{liang2025tabletalk}
Jenny~T Liang, Aayush Kumar, Yasharth Bajpai, Sumit Gulwani, Vu Le, Chris Parnin, Arjun Radhakrishna, Ashish Tiwari, Emerson Murphy-Hill, and Gustavo Soares.
\newblock {TableTalk}: Scaffolding spreadsheet development with a language agent.
\newblock \emph{ACM Transactions on Computer-Human Interaction}, 32\penalty0 (6):\penalty0 1--49, 2025.

\bibitem[Liu et~al.(2023)Liu, Iter, Xu, Wang, Xu, and Zhu]{liu2023geval}
Yang Liu, Dan Iter, Yichong Xu, Shuohang Wang, Ruochen Xu, and Chenguang Zhu.
\newblock {G-Eval}: {NLG} evaluation using {GPT}-4 with better human alignment.
\newblock In \emph{EMNLP}, 2023.

\bibitem[Ma et~al.(2024)Ma, Zhang, Zhang, Yu, Zhang, Zhang, Luo, Wang, and Tang]{ma2024spreadsheetbench}
Zeyao Ma, Bohan Zhang, Jing Zhang, Jifan Yu, Xiaokang Zhang, Xiaohan Zhang, Sijia Luo, Xi Wang, and Jie Tang.
\newblock {SpreadsheetBench}: Towards challenging real world spreadsheet manipulation.
\newblock In \emph{NeurIPS}, 2024.

\bibitem[Min et~al.(2023)Min, Krishna, Lyu, Lewis, Yih, Koh, Iyyer, Zettlemoyer, and Hajishirzi]{min2023factscore}
Sewon Min, Kalpesh Krishna, Xinxi Lyu, Mike Lewis, Wen-tau Yih, Pang Koh, Mohit Iyyer, Luke Zettlemoyer, and Hannaneh Hajishirzi.
\newblock {FActScore}: Fine-grained atomic evaluation of factual precision in long form text generation.
\newblock In \emph{EMNLP}, 2023.

\bibitem[{OpenAI}(2026{\natexlab{a}})]{openai2026codex}
{OpenAI}.
\newblock {Codex}.
\newblock Official GitHub Repository, 2026{\natexlab{a}}.

\bibitem[{OpenAI}(2026{\natexlab{b}})]{openai2026gpt56}
{OpenAI}.
\newblock Using {GPT-5.6}.
\newblock OpenAI API Documentation, 2026{\natexlab{b}}.

\bibitem[{OpenAI}(2026{\natexlab{c}})]{openai2026gpt6}
{OpenAI}.
\newblock Using {GPT-6}.
\newblock OpenAI API Documentation, 2026{\natexlab{c}}.

\bibitem[{OpenCode}(2026)]{opencode2026}
{OpenCode}.
\newblock {OpenCode}.
\newblock Official GitHub Repository, 2026.

\bibitem[Ozden et~al.(2026)Ozden, VS, Horoz, Kara, Kim, and Rehg]{ozden2026arcdeck}
Tarik~Can Ozden, Sachidanand VS, Furkan Horoz, Ozgur Kara, Junho Kim, and James~Matthew Rehg.
\newblock Narrative-driven paper-to-slide generation via {ArcDeck}.
\newblock \emph{arXiv preprint arXiv:2604.11969}, 2026.

\bibitem[Saad-Falcon et~al.(2024)Saad-Falcon, Khattab, Potts, and Zaharia]{saadfalcon2024ares}
Jon Saad-Falcon, Omar Khattab, Christopher Potts, and Matei Zaharia.
\newblock {ARES}: An automated evaluation framework for retrieval-augmented generation systems.
\newblock In \emph{NAACL}, 2024.

\bibitem[{Tencent Hy Team}(2026{\natexlab{a}})]{tencent2026hy4}
{Tencent Hy Team}.
\newblock {Hy4} system card.
\newblock Tencent Hy Technical Report / System Card, 2026{\natexlab{a}}.

\bibitem[{Tencent Hy Team}(2026{\natexlab{b}})]{tencent2026hy4flash}
{Tencent Hy Team}.
\newblock Introducing {Hy4-Flash}: Ultimate cost-efficiency for everyday productivity.
\newblock Tencent Hy Research Blog, 2026{\natexlab{b}}.

\bibitem[Wang et~al.(2026{\natexlab{a}})Wang, Wang, Deng, Xie, Li, Zhang, Wang, Lu, Gong, Li, et~al.]{wang2026computer}
Bowen Wang, Xinyuan Wang, Jiaqi Deng, Tianbao Xie, Ryan Li, Yanzhe Zhang, Junli Wang, Dunjie Lu, Zicheng Gong, Gavin Li, et~al.
\newblock {Computer Agent Arena}: Toward human-centric evaluation and analysis of computer-use agents.
\newblock In \emph{ICLR}, 2026{\natexlab{a}}.

\bibitem[Wang et~al.(2026{\natexlab{b}})Wang, Chi, Li, Hong, Shan, Gao, Yang, Zheng, Xiao, and Na]{wang2026pptbench}
Xiaoqiu Wang, Yizhe Chi, Wenyi Li, Deyao Hong, Zhihan Shan, Mingju Gao, Kaisen Yang, Youjie Zheng, Calvin Xiao, and Qinhuai Na.
\newblock {PPTBench}: Can coding agents reconstruct the visual world through structured, editable slides?
\newblock \emph{arXiv preprint arXiv:2609.29718}, 2026{\natexlab{b}}.

\bibitem[Wang et~al.(2024)Wang, Cui, Zhong, Zhang, Yin, Lin, and Shang]{wang2024officebench}
Zilong Wang, Yuedong Cui, Li Zhong, Zimin Zhang, Da Yin, Bill~Yuchen Lin, and Jingbo Shang.
\newblock {OfficeBench}: Benchmarking language agents across multiple applications for office automation.
\newblock \emph{arXiv preprint arXiv:2407.19056}, 2024.

\bibitem[Wei et~al.(2024)Wei, Yang, Song, Lu, Hu, Huang, Tran, Peng, Liu, Huang, Du, and Le]{wei2024safe}
Jerry Wei, Chengrun Yang, Xinying Song, Yifeng Lu, Nathan Hu, Jie Huang, Dustin Tran, Daiyi Peng, Ruibo Liu, Da Huang, Cosmo Du, and Quoc~V. Le.
\newblock Long-form factuality in large language models.
\newblock In \emph{NeurIPS}, 2024.

\bibitem[Xie et~al.(2024)Xie, Zhang, Chen, Li, Zhao, Cao, Toh, Cheng, Shin, Lei, Liu, Xu, Zhou, Savarese, Xiong, Zhong, and Yu]{xie2024osworld}
Tianbao Xie, Danyang Zhang, Jixuan Chen, Xiaochuan Li, Siheng Zhao, Ruisheng Cao, Jing~Hua Toh, Zhoujun Cheng, Dongchan Shin, Fangyu Lei, Yitao Liu, Yiheng Xu, Shuyan Zhou, Silvio Savarese, Caiming Xiong, Victor Zhong, and Tao Yu.
\newblock {OSWorld}: Benchmarking multimodal agents for open-ended tasks in real computer environments.
\newblock In \emph{NeurIPS}, 2024.

\bibitem[Xu et~al.(2025)Xu, Song, Li, Tang, Jain, Bao, Wang, Zhou, Guo, Cao, Yang, Lu, Martin, Su, Maben, Mehta, Chi, Jang, Xie, Zhou, and Neubig]{xu2025agentcompany}
Frank~F. Xu, Yufan Song, Boxuan Li, Yuxuan Tang, Kritanjali Jain, Mengxue Bao, Zora~Zhiruo Wang, Xuhui Zhou, Zhitong Guo, Murong Cao, Mingyang Yang, Hao~Yang Lu, Amaad Martin, Zhe Su, Leander~Melroy Maben, Raj Mehta, Wayne Chi, Lawrence~Keunho Jang, Yiqing Xie, Shuyan Zhou, and Graham Neubig.
\newblock {TheAgentCompany}: Benchmarking {LLM} agents on consequential real world tasks.
\newblock In \emph{NeurIPS}, 2025.

\bibitem[Yang et~al.(2026)Yang, Li, Ren, Lu, Wang, Huang, Zong, Zhan, and Li]{yang2026slidesgenbench}
Yunqiao Yang, Wenbo Li, Houxing Ren, Zimu Lu, Ke Wang, Zhiyuan Huang, Zhuofan Zong, Mingjie Zhan, and Hongsheng Li.
\newblock {SlidesGen-Bench}: Evaluating slides generation via computational and quantitative metrics.
\newblock In \emph{EMNLP}, 2026.

\bibitem[{Z.ai}(2026)]{zai2026glm53}
{Z.ai}.
\newblock {GLM-5.3-Flash}.
\newblock Official Hugging Face Model Card, 2026.

\bibitem[Zhang et~al.(2025)Zhang, Huang, Ni, Mu, Qin, He, Wang, Yang, Zhao, Du, et~al.]{zhang2025ufo2}
Chaoyun Zhang, He Huang, Chiming Ni, Jian Mu, Si Qin, Shilin He, Lu Wang, Fangkai Yang, Pu Zhao, Chao Du, et~al.
\newblock {UFO2}: The desktop {AgentOS}.
\newblock \emph{arXiv preprint arXiv:2504.14603}, 2025.

\bibitem[Zheng et~al.(2025)Zheng, Guan, Kong, Zhang, Zheng, Zhou, Lin, Lu, Han, and Sun]{zheng2025pptagent}
Hao Zheng, Xinyan Guan, Hao Kong, Wenkai Zhang, Jia Zheng, Weixiang Zhou, Hongyu Lin, Yaojie Lu, Xianpei Han, and Le Sun.
\newblock {PPTAgent}: Generating and evaluating presentations beyond text-to-slides.
\newblock In \emph{EMNLP}, 2025.

\bibitem[Zhou et~al.(2024)Zhou, Xu, Zhu, Zhou, Lo, Sridhar, Cheng, Ou, Bisk, Fried, Alon, and Neubig]{zhou2024webarena}
Shuyan Zhou, Frank~F. Xu, Hao Zhu, Xuhui Zhou, Robert Lo, Abishek Sridhar, Xianyi Cheng, Tianyue Ou, Yonatan Bisk, Daniel Fried, Uri Alon, and Graham Neubig.
\newblock {WebArena}: A realistic web environment for building autonomous agents.
\newblock In \emph{ICLR}, 2024.

\end{thebibliography}
}

\clearpage
\setcounter{page}{1}
\renewcommand{\thepage}{S\arabic{page}}
\maketitlesupplementary
\appendix

\section{Benchmark Construction}
\label{app:benchmark}

\subsection{Benchmark Construction Process}

We built 192 presentation generation tasks in four stages,
guided by core task intents and deliverable constraints
extracted from user prompts.

\paragraph{1. Request Pattern Identification.}
A keyword scan of the first user turn in each conversation
identified approximately 14,700 candidate requests in a log
snapshot. We removed system wrappers and tool references, then
filtered requests by length and excluded apparent editing or
continuation requests and those that depended on unavailable
materials. For deduplication, we extracted character 5-grams
from the first 3,000 characters of each normalized request and
compared candidates with one another and with existing tasks.
We treated requests as near duplicates when their Jaccard
similarity was at least 0.60 or their 5-gram containment was at
least 0.85. Within the candidate pool, we retained
longer requests when removing near duplicates.

\paragraph{2. Intent Profiling.}
We used a language model to extract the generation objective,
intended audience, formatting and deliverable constraints, and
required reference materials. These profiles helped determine
whether a request called for a new presentation and supplied
enough context to complete the task. We also used the profiles
to label each candidate's topic and primary input modality.

\paragraph{3. Task Curation.}
We selected eligible tasks across five primary input modalities:
text, documents, spreadsheets, web inputs, and images. We used
the observed request distribution to guide task selection while
maintaining sufficient coverage across modalities, encouraged diversity within
each topic, and limited how many new tasks could come from the
same user or share a topic and difficulty combination. We extracted
core task intents and deliverable constraints from de-identified
prompts and synthesized new task instructions and attachment
(if applicable), ensuring no original user data is retained.

\paragraph{4. Benchmark Assembly.}
Before finalizing the benchmark, we combined rule-based checks,
attachment text extraction, optical character recognition (OCR),
and manual review of the candidate tasks by two experts. We checked task feasibility, consistency between
instructions and attachments, and potential privacy risks in text
and images. Based on the review, we revised task instructions
or materials and removed unsuitable tasks, yielding 192 tasks.

\begin{table}[t]
\centering
\small
\caption{\textbf{Task metadata in the 192-task release.}
All percentages use 192 tasks as the denominator.}
\label{tab:app_task_stats}
\setlength{\tabcolsep}{3pt}
\renewcommand{\arraystretch}{1.2}
\begin{tabular}{llrr}
Dimension & Category & Count & Share (\%) \\
\shline
\multirow{8}{*}{Topic} & Work reports & 34 & 17.7 \\
 & Training & 32 & 16.7 \\
 & Technical/data & 24 & 12.5 \\
 & Marketing & 24 & 12.5 \\
 & Product/company & 24 & 12.5 \\
 & Strategy & 22 & 11.5 \\
 & Personal/academic & 17 & 8.9 \\
 & Policy/process & 15 & 7.8 \\
\hline
\addlinespace
\multirow{5}{*}{Input modality} & Text & 93 & 48.4 \\
 & Document & 61 & 31.8 \\
 & Image & 23 & 12.0 \\
 & Spreadsheet & 10 & 5.2 \\
 & Web & 5 & 2.6 \\
\hline
\addlinespace
\multirow{3}{*}{Request style} & Structured & 130 & 67.7 \\
 & Long-form & 30 & 15.6 \\
 & Short & 32 & 16.7 \\
\hline
\addlinespace
\multirow{3}{*}{Difficulty} & Easy & 25 & 13.0 \\
 & Medium & 88 & 45.8 \\
 & Hard & 79 & 41.1 \\
\hline
\addlinespace
\multirow{4}{*}{Presentation length} & Single slide & 21 & 10.9 \\
 & Short/unspecified & 143 & 74.5 \\
 & Medium & 19 & 9.9 \\
 & Long & 9 & 4.7 \\
\end{tabular}
\end{table}

\subsection{Task Difficulty and Metadata}
Table~\ref{tab:app_task_stats} summarizes the benchmark metadata.
Each task record contains a unique identifier, request text,
attachment list, expected deliverable, language metadata,
topic, difficulty, input modality, request style,
presentation length, and external-web dependency.
Attachment metadata additionally includes file format,
role, relative path, size, and content hash.
Explicit slide-count requirements determine the
required presentation length.

The benchmark includes 25 easy, 88 medium, and 79 hard tasks.
Difficulty is defined as a task attribute rather than
inferred from model evaluation scores.
Input modality describes the primary form of information
provided to the agent, while attachment manifests record
individual source files. Request style and presentation
length characterize separate task dimensions.
Evaluation considers the complete request and all
supplied materials.

\subsection{Task Distribution and Examples}

Table~\ref{tab:app_input_matrix} summarizes the attachment and external-web requirements of the 192 tasks. Among them, 100 tasks (52.1\%) include reference attachments, while 43 (22.4\%) require external web information. Twelve tasks require both,  showing that these two forms of input dependency are distinct but partially overlapping.

The collection contains 192 attachment files: 93 DOCX, 49 PNG, 19 PDF, 15 XLSX, 10 HTML, and 6 Markdown files. Attachment counts are distinct from both task counts and the number of source-dependent tasks.
For categorical distributions $p$ and $q$ defined
over the same category set $\mathcal{C}$,
total variation distance (TVD) is defined as
\begin{equation}
\operatorname{TVD}(p,q)
=\frac{1}{2}\sum_{c\in\mathcal{C}}|p(c)-q(c)|.
\end{equation}

We compare benchmark distributions with  the observed real-world request distributions across topic, input modality,
and presentation length.
The corresponding TVDs are 0.100, 0.122, and 0.133,
respectively, with a mean of 0.118
(Table~\ref{tab:distribution_alignment} in the main paper).
These low marginal TVDs indicate close alignment between the benchmark and observed requests across all three dimensions.

\begin{table}[t]
\centering
\small
\caption{\textbf{Attachment and web requirements} (task counts).
}
\label{tab:app_input_matrix}
\setlength{\tabcolsep}{4pt}
\renewcommand{\arraystretch}{1.2}
\begin{tabular}{@{}lrrr@{}}
 & Web not required & Web required & Total \\
\shline
No attachment & 61 & 31 & 92 \\
Attachment & 88 & 12 & 100 \\
\shline
\textbf{Total} & \textbf{149} & \textbf{43} & \textbf{192} \\
\end{tabular}
\end{table}

Table~\ref{tab:app_task_examples} illustrates three representative tasks with distinct capability demands: constrained single-slide synthesis, multi-document integration, and numerical reasoning. These examples highlight the diversity of generation objectives and the need to evaluate instruction following, source faithfulness, and presentation quality jointly.

\begin{table*}[t]
\centering
\caption{\textbf{Representative benchmark tasks.}
Three examples illustrating diverse task requirements,
constraints, and capability demands.
}
\label{tab:app_task_examples}
\vspace{-0.2cm}
\begingroup
\small
\setlength{\tabcolsep}{4pt}
\renewcommand{\arraystretch}{1.2}

\renewcommand{\arraystretch}{1.2}
\begin{tabularx}{\textwidth}{
    @{}
    >{\raggedright\arraybackslash}p{0.22\textwidth}
    >{\raggedright\arraybackslash}X
    @{}
}
Case & Description \\
\shline

\textbf{Single-Slide Synthesis}
&
\textbf{Task:} Summarize an AI-assisted experimental
workflow and its potential applications in one slide.

\textbf{Constraints:} Distinguish proposed methods from potential applications while respecting a strict slide limit.

\textbf{Capabilities:} Content synthesis,
instruction following, and visual hierarchy.
\\

\hline

\textbf{Multi-Document Feasibility Report}
&
\textbf{Task:} Create a deck for a project feasibility
meeting from three supplied reports on a pediatric
drug's research, market, and product information.

\textbf{Constraints:} Produce 20--25 slides in a
rigorous pharmaceutical style rather than a generic
business style, with content grounded in all three reports.

\textbf{Capabilities:} Multi-document integration,
long-form structure planning, and source faithfulness.
\\

\hline

\textbf{Operational Analysis}
&
\textbf{Task:} Generate an annual business review
and next-year plan from fictional operating data.

\textbf{Constraints:} Ensure accurate numerical
calculations and distinguish targets
from achieved results.

\textbf{Capabilities:} Numerical reasoning,
source faithfulness, and information prioritization.
\\

\end{tabularx}
\endgroup
\end{table*}
\vspace{-0.2cm}

\subsection{Comparison with Existing Slide Benchmarks}
\label{app:benchmark_comparison}

Table~\ref{tab:app_benchmark_comparison} compares existing presentation benchmarks in terms of benchmark characteristics and evaluation capabilities.
SlidesBench~\cite{ge2025autopresent} and
PPTBench~\cite{wang2026pptbench} focus on individual slides
or scientific diagrams, while PPTEval~\cite{zheng2025pptagent},
PresentBench~\cite{chen2026presentbench}, and
DECKBench~\cite{jang2026deckbench} extend evaluation to
full-deck generation.
SlidesGen-Bench~\cite{yang2026slidesgenbench} emphasizes
multi-dimensional quality assessment, whereas
PPT-Eval~\cite{gandhi2026ppteval} (distinct from PPTEval) evaluates presentation creation
and editing through task-specific rubrics.
\paper uses the distribution of real-world requests to guide task
curation and evaluates the resulting editable decks. It reports
separate scores and traceable evidence for structural quality,
content reliability, and visual quality, helping identify specific
failure modes.

\begin{table*}[t]
\centering
\caption{\textbf{Comparison with existing presentation benchmarks.}
\yes: explicitly supported;
\partialyes: partially supported;
\no: not explicitly addressed.}
\label{tab:app_benchmark_comparison}
\vspace{-0.2cm}
\small
\setlength{\tabcolsep}{2pt}
\renewcommand{\arraystretch}{1.25}

\renewcommand{\arraystretch}{1.2}
\begin{tabularx}{\textwidth}{
    l *{7}{>{\centering\arraybackslash}X}
}

& \multicolumn{3}{c}{Benchmark Characteristics}
& \multicolumn{4}{c}{Evaluation Capabilities} \\

\cmidrule(lr){2-4}
\cmidrule(lr){5-8}
\addlinespace[3pt]

Benchmark
& \shortstack{Distributional\\Alignment}
& \shortstack{Full-Deck\\Generation}
& \shortstack{Editable\\Output}
& \shortstack{Structural\\Checks}
& \shortstack{Content\\Verification}
& \shortstack{Visual\\Assessment}
& \shortstack{Fine-Grained\\Diagnosis} \\

\shline

SlidesBench~\cite{ge2025autopresent}
& \no & \no & \no & \no & \no & \yes & \no \\

PPTEval~\cite{zheng2025pptagent}
& \no & \yes & \yes & \no & \partialyes & \yes & \no \\

SlidesGen-Bench~\cite{yang2026slidesgenbench}
& \no & \partialyes & \yes & \partialyes
& \partialyes & \yes & \no \\

PresentBench~\cite{chen2026presentbench}
& \no & \yes & \partialyes & \partialyes
& \yes & \yes & \yes \\

DECKBench~\cite{jang2026deckbench}
& \no & \yes & \yes & \partialyes
& \yes & \yes & \partialyes \\

PPTBench~\cite{wang2026pptbench}
& \no & \no & \yes & \yes & \no & \yes & \partialyes \\

PPT-Eval~\cite{gandhi2026ppteval}
& \no & \partialyes & \yes & \yes
& \partialyes & \yes & \yes \\

\shline

\rowcolor{mypink!28}
\textbf{\paper (Ours)}
& \yes & \yes & \yes & \yes & \yes & \yes & \yes \\

\end{tabularx}
\end{table*}

\newpage
\section{Experimental Setup}
\label{app:implementation}

\subsection{Generation Systems and Execution Protocol}

We evaluate twelve agent configurations across three
execution harnesses: Codex CLI~\cite{openai2026codex},
Claude Code~\cite{anthropic2026claudecode}, and OpenCode~\cite{opencode2026}.
The three GPT configurations~\cite{openai2026gpt56,openai2026gpt6} use
Codex CLI with medium reasoning effort, while Opus 5.5 and
Sonnet 5.5~\cite{anthropic2026claude55} use Claude Code at medium effort.
Under OpenCode, Hy4~\cite{tencent2026hy4}, Hy4-Flash~\cite{tencent2026hy4flash},
DeepSeek-V4.1-Flash-1017~\cite{deepseek2026v41flash1017}, and
DeepSeek-V4-Pro~\cite{deepseek2026v4} run at high effort;
GLM-5.3-Flash~\cite{zai2026glm53} and Kimi-K3~\cite{moonshot2026kimik3}
run at max effort; and Qwen3.7-Plus~\cite{qwen2026qwen37} runs with
native thinking mode.

All configurations execute the same 192 tasks, including their reference attachments when applicable, under
identical sandbox environments and tool permissions,
producing editable PPTX files.
Each run operates in an isolated workspace and is
logged for reproducibility.

\subsection{Artifact Processing and Evaluation Pipeline}
\label{sec:app_eval_pipeline}

L1 assesses structural quality through deterministic structural checks using LibreOffice rendering and
object-tree inspection.
L2 assesses content reliability using the base DeepSeek-V4.1-Flash~\cite{deepseek2026v41flash} (distinct from
the later evaluated release DeepSeek-V4.1-Flash-1017~\cite{deepseek2026v41flash1017}) for evidence-grounded
content verification, supported by a separate web-retrieval tool for external
facts.
L3  assesses visual quality using Gemini-3.1-Pro-Preview~\cite{google2026gemini31pro} (external to the
twelve evaluated agent configurations) for slide- and
deck-level visual assessment.
Because L2 performs structured evidence verification with deterministic local
scoring rather than holistic preference rating, we observe no self-preference
bias from the DeepSeek family overlap: DeepSeek-V4.1-Flash-1017 ranks 8th
(84.49) and DeepSeek-V4-Pro ranks 10th (82.40) on L2, well behind cross-family
leaders, whereas DeepSeek-V4.1-Flash-1017 leads on L3 (65.52) under the
external Gemini-3.1-Pro-Preview judge.

\subsection{L0 Validity and Failure Handling}

L0 verifies basic deliverability, including file
format, slide-data integrity, and parsing and
rendering feasibility. 

Of the $192 \times 12 = 2{,}304$ task--model outputs, 2,236 pass L0 validation
and 68 are invalid outputs. Table~\ref{tab:app_l0_failures} summarizes
failures by configuration and cause. GPT-5.6-Luna accounts for 53 failures,
mostly due to invalid text attributes and malformed relationships. All failures in the other configurations stem from invalid coordinate attributes.
Outputs failing L0 are excluded from subsequent L1--L3 evaluation and assigned zero scores for L1--L3 and Overall when computing benchmark-wide averages.

\begin{table}[h]
\centering
\small
\caption{\textbf{L0 failures by configuration and cause.}
Configurations without failures are omitted.
Rel.: malformed relationships or relationship namespaces;
Text: invalid paragraph, font, or wrapping attributes;
Coord.: invalid coordinate attributes;
Pkg.: missing slide data, XML syntax, or package-structure errors.}
\label{tab:app_l0_failures}
\vspace{-0.2cm}
\setlength{\tabcolsep}{3pt}
\renewcommand{\arraystretch}{1.2}
\begin{tabular*}{\columnwidth}{@{\extracolsep{\fill}}lrrrrr@{}}
Configuration & Rel. & Text & Coord. & Pkg. & Total \\
\shline
GPT-5.6-Luna & 20 & 27 & 1 & 5 & 53 \\
DeepSeek-V4-Pro & 0 & 0 & 5 & 0 & 5 \\
GLM-5.3-Flash & 0 & 0 & 4 & 0 & 4 \\
Kimi-K3 & 0 & 0 & 4 & 0 & 4 \\
Qwen3.7-Plus & 0 & 0 & 1 & 0 & 1 \\
Hy4-Flash & 0 & 0 & 1 & 0 & 1 \\
\shline
\textbf{Total} & \textbf{20} & \textbf{27} & \textbf{16} & \textbf{5} & \textbf{68} \\
\end{tabular*}
\end{table}

Following the scoring protocol in Section~\ref{sec:setup}, the 68 invalid artifacts remain in the full leaderboard with zero L1--L3 and Overall scores.
Conditional analyses requiring readable slide content are conducted on 2,236 valid outputs.

\subsection{Alignment with Human Judgments}
\label{app:fine_grained_alignment}

We conduct supplementary validation across structural
quality, content reliability, and visual quality to examine
the evaluator's ability to identify different defect types.
L1 and L3 are compared against human review using
precision (P), recall (R), and their harmonic mean
$F_1=2PR/(P+R)$. L2 is assessed by detecting
known injected errors.

\paragraph{L1 Structural Defect Detection.}

Experts reviewed each detector finding on the rendered
slide. They confirmed valid findings, rejected false
positives, and corrected defect categories or bounding
boxes where necessary. They also inspected the entire
slide for missed defects, including slides with no reported
findings.

The structural validation covers 500 slides from 307
decks, containing 614 human-confirmed defects.
Precision is the fraction of reported
findings that correspond to valid defects; recall is the
fraction of human-confirmed defects that are detected.
As shown in Table~\ref{tab:app_l1_human_alignment},
L1 achieves an overall $F_1$ of 91.3\%,
with particularly strong detection of card-text overflow
(95.2\%) and text collision (94.0\%).
These results show that L1 closely matches expert annotations in localizing common structural defects, supporting its reliability for automated structural diagnosis.

\begin{table}[t]
\centering
\small
\caption{\textbf{L1 defect detection against human review.}
}
\label{tab:app_l1_human_alignment}
\vspace{-0.2cm}
\setlength{\tabcolsep}{3pt}
\renewcommand{\arraystretch}{1.2}
\begin{tabular*}{\columnwidth}{@{\extracolsep{\fill}}lrrr@{}}
Defect type & P $\uparrow$ & R $\uparrow$ & $F_1$ $\uparrow$ \\
\shline
\multicolumn{4}{@{}l}{\textbf{Overflow}} \\
\hspace*{0.65em}Canvas overflow & 95.8 & 85.7 & 90.5 \\
\hspace*{0.65em}Nested-card overflow & 100.0 & 59.0 & 74.2 \\
\hspace*{0.65em}Card-text overflow & 93.6 & 96.8 & 95.2 \\
\hspace*{0.65em}Table-text overflow & 100.0 & 68.8 & 81.5 \\
\hspace*{0.65em}Footer crosses card boundary & 100.0 & 66.7 & 80.0 \\
\hline
\addlinespace[3pt]
\multicolumn{4}{@{}l}{\textbf{Overlap}} \\
\hspace*{0.65em}Hidden text & 100.0 & 96.0 & 98.0 \\
\hspace*{0.65em}Partial occlusion & 95.5 & 81.6 & 88.0 \\
\hspace*{0.65em}Text collision & 95.7 & 92.3 & 94.0 \\
\hspace*{0.65em}Harmful fill overlap & 94.4 & 75.5 & 83.9 \\
\hline
\addlinespace[3pt]
\multicolumn{4}{@{}l}{\textbf{Layout}} \\
\hspace*{0.65em}Insufficient nested-card spacing & 66.7 & 100.0 & 80.0 \\
\hline
\addlinespace[3pt]
\multicolumn{4}{@{}l}{\textbf{Asset integrity}} \\
\hspace*{0.65em}Image distortion & 96.7 & 100.0 & 98.3 \\
\hspace*{0.65em}Low effective resolution & 66.7 & 100.0 & 80.0 \\
\hspace*{0.65em}Image decoding failure & 100.0 & 100.0 & 100.0 \\
\shline
\textbf{Overall} & \textbf{94.9} & \textbf{87.9} & \textbf{91.3}  \\
\end{tabular*}
\end{table}

\paragraph{L2 Controlled Error Detection.}
We constructed 80 original--perturbed deck pairs, with the same user
request, reference materials, and attachments for both decks in each pair.
Each perturbed deck was created from its original counterpart by introducing exactly one controlled error, while leaving all other content unchanged. To create each variant, we replaced one contiguous text span on a single
slide or deleted one slide. Each change introduced one of five types of error.

\begin{itemize}
    \item \textbf{Numerical error.} We altered a number found in both
    the deck and the source by swapping adjacent digits (e.g., 420 to 240)
    or shifting a year by one.
    \item \textbf{Source-material contradiction.} We rewrote a statement
    to contradict a passage in the source and recorded the corresponding~passage.
    \item \textbf{External factual error.} We altered an existing,
    publicly verifiable claim from outside the supplied materials
    (e.g., changing DHL's founding location from the United States to the United~Kingdom).
    \item \textbf{Organizational or cross-slide logical error.} We
    rewrote text to contradict or repeat content on another slide and
    recorded the other slide's number and relevant text.
    \item \textbf{Omitted user requirement.} We quoted a specific,
    verifiable requirement from the user request and deleted a slide that
    addressed it.
\end{itemize}

As Table~\ref{tab:app_l2_injected_detection} shows, L2 detects 82.5\% of injected errors overall, with successful detection in all five categories. Detection was strongest for
errors that could be checked against the supplied source material,
followed by organizational and cross-slide logical errors.

\begin{table}[t]
\centering
\small
\caption{\textbf{L2 detection of injected errors.}}
\label{tab:app_l2_injected_detection}
\vspace{-0.2cm}
\setlength{\tabcolsep}{3pt}
\renewcommand{\arraystretch}{1.2}
\begin{tabular*}{\columnwidth}{@{\extracolsep{\fill}}lrrr@{}}
Injected error & Detected & Pairs & Rate (\%) $\uparrow$ \\
\shline
Numerical error & 13 & 14 & 92.9 \\
Source-material contradiction & 14 & 15 & 93.3 \\
External factual error & 11 & 16 & 68.8 \\
Organizational/cross-slide logic & 16 & 19 & 84.2 \\
Omitted user requirement & 12 & 16 & 75.0 \\
\shline
\textbf{Overall} & \textbf{66} & \textbf{80} & \textbf{82.5} \\
\end{tabular*}
\end{table}

\begin{table}[ht]
\centering
\small
\caption{\textbf{L3 alignment by visual dimension.}
}
\label{tab:app_l3_human_alignment}
\vspace{-0.2cm}
\setlength{\tabcolsep}{4pt}
\renewcommand{\arraystretch}{1.2}
\begin{tabular*}{\columnwidth}{@{\extracolsep{\fill}}lrrr@{}}
Dimension & P $\uparrow$ & R $\uparrow$ & $F_1$ $\uparrow$ \\
\shline
\textbf{Information hierarchy} & 86.8 & 92.5 & 89.6 \\
\hspace*{0.65em}Redundant title & 81.8 & 100.0 & 90.0 \\
\hspace*{0.65em}Repeated content & 81.8 & 75.0 & 78.3 \\
\hspace*{0.65em}Disordered information & 97.3 & 87.8 & 92.3 \\
\hline
\textbf{Composition and alignment} & 70.5 & 68.3 & 69.4 \\
\hspace*{0.65em}Uneven container padding & 65.0 & 39.4 & 49.1 \\
\hspace*{0.65em}Local layout disorder & 87.3 & 62.0 & 72.5 \\
\hspace*{0.65em}Misaligned containers or columns & 51.1 & 76.7 & 61.3 \\
\hspace*{0.65em}Misaligned card number block & 83.3 & 83.3 & 83.3 \\
\hspace*{0.65em}Misaligned ordered-list marker & 55.2 & 69.6 & 61.5 \\
\hspace*{0.65em}Misaligned unordered-list marker & 76.6 & 87.8 & 81.8 \\
\hspace*{0.65em}Misaligned elements in parallel cards & 63.0 & 85.0 & 72.3 \\
\hline
\textbf{Visual expression} & 88.1 & 85.5 & 86.8 \\
\hspace*{0.65em}Inappropriate image use & 84.4 & 79.4 & 81.8 \\
\hspace*{0.65em}Icon quality issue & 91.7 & 78.6 & 84.6 \\
\hspace*{0.65em}Distracting decoration & 90.0 & 78.3 & 83.7 \\
\hspace*{0.65em}Missing required visualization & 95.8 & 95.8 & 95.8 \\
\hspace*{0.65em}Unsuitable visualization form & 77.4 & 92.3 & 84.2 \\
\hline
\textbf{Template dependence} & 90.2 & 97.2 & 93.6 \\
\hspace*{0.65em}Generic template & 90.3 & 98.1 & 94.0 \\
\hspace*{0.65em}Generic decoration & 80.0 & 57.1 & 66.7 \\
\hline
\textbf{Theme adaptation} & 79.4 & 93.1 & 85.7 \\
\hspace*{0.65em}Style--topic mismatch & 79.4 & 93.1 & 85.7 \\
\hline
\textbf{Typography} & 75.8 & 67.0 & 71.1 \\
\hspace*{0.65em}Low legibility & 75.0 & 68.6 & 71.6 \\
\hspace*{0.65em}Background interference & 77.8 & 63.6 & 70.0 \\
\hline
\textbf{Color harmony} & 81.8 & 61.4 & 70.1 \\
\hspace*{0.65em}Incoherent palette & 76.0 & 82.6 & 79.2 \\
\hspace*{0.65em}Misused color intensity & 100.0 & 28.6 & 44.4 \\
\hspace*{0.65em}Poor color finish & 100.0 & 42.9 & 60.0 \\
\hline
\textbf{Narrative flow} & 100.0 & 50.0 & 66.7 \\
\hspace*{0.65em}Cross-slide repetition & 100.0 & 50.0 & 66.7 \\
\hspace*{0.65em}Narrative discontinuity & 100.0 & 50.0 & 66.7 \\
\hline
\textbf{Visual consistency} & 100.0 & 66.7 & 80.0 \\
\hspace*{0.65em}Boundary slides disconnected & 100.0 & 100.0 & 100.0 \\
\hspace*{0.65em}Background lightness shifts & 100.0 & 100.0 & 100.0 \\
\hspace*{0.65em}Fragmented visual system & 100.0 & 100.0 & 100.0 \\
\hline
\textbf{Excessive whitespace} & 72.8 & 62.4 & 67.2 \\
\shline
\textbf{Overall} & \textbf{81.6} & \textbf{76.0} & \textbf{78.7} \\
\end{tabular*}
\end{table}

\paragraph{L3 Visual Defect Detection.}
For slide-level review, experts considered the rendered
slide and the relevant task requirements. For deck-level
review, they inspected slides in sequence to verify
cross-slide relationships. They could correct the
location, category, severity, or scope of reported
defects, judging severity separately from scope.
Each missed defect required a written explanation.
Localized defects were marked with one or more bounding
boxes, and slide-wide or deck-wide defects could be recorded
without a box.

The L3 validation covers 1,000 slides and 30 decks.
Whitespace detection is evaluated on 400 slides with 170 annotated regions.
Table~\ref{tab:app_l3_human_alignment} reports subcategories with defined
precision and recall, while dimension-level metrics account for all
annotated defects. The results show strong agreement with expert reviewers
on whether layouts are overly generic and whether the information hierarchy
is clear. Agreement on missing visualizations also supports using
L3 to identify where slides need visuals to communicate essential content.

\paragraph{Cross-Judge Agreement and Deck-Level Human Ranking.}
On a separate set of 80 paired decks, we compare the L2 scoring direction
against GPT-6-Astra as an independent judge, achieving 85.0\% directional
agreement (Table~\ref{tab:human_alignment}b in the main paper). For
deck-level ranking agreement (Table~\ref{tab:human_alignment}c), three
design experts independently review and rank 120 sampled valid decks
according to overall presentation quality; correlating the aggregated human
rankings with overall evaluator scores yields Spearman $\rho=0.782$ and
Kendall $\tau_b=0.603$.

\section{Multi-Level Evaluation Specification}
\label{app:evaluation}

\begin{figure*}[t]
    \centering
    \includegraphics[width=\textwidth]{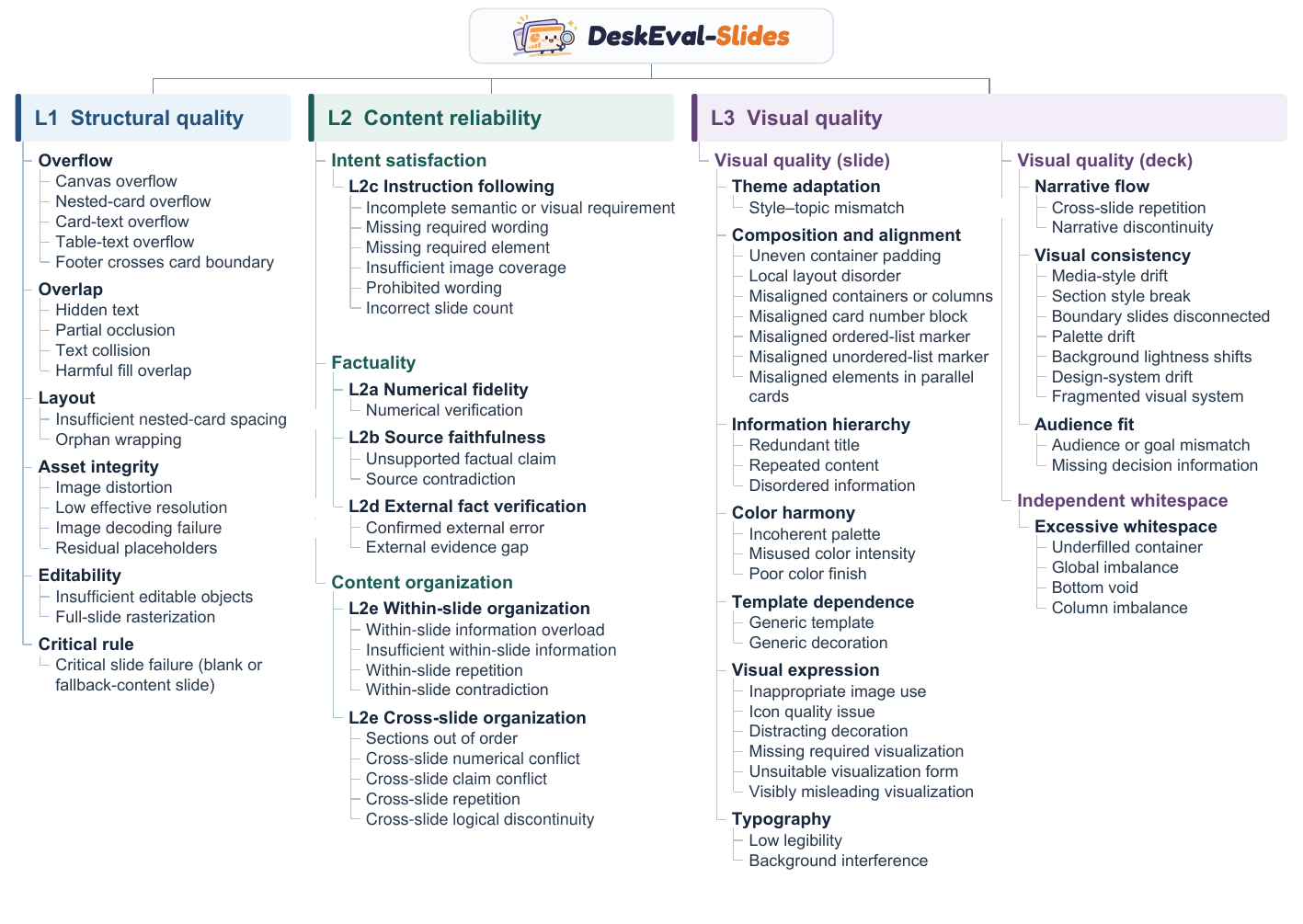}
    \caption{\textbf{Fine-grained diagnostic taxonomy across L1--L3.}
    L1 groups structural checks by dimension. L2 groups verification modules
    by intent satisfaction, factuality, and content organization. L3 groups
    visual criteria by scope and reports excessive whitespace separately.}
    \label{fig:app_failure_taxonomy}
\end{figure*}

\subsection{Evaluation Overview}

The evaluator uses the user request, source materials,
original PPTX, and rendered slides to assess artifact
validity (L0), structural quality (L1), content reliability
(L2), and visual quality (L3).
The levels share evidence identities but follow
independent scoring rules.
Each diagnostic finding records its evaluation level,
scope, supporting evidence, and disposition, and is
incorporated into the corresponding scoring procedure.
Figure~\ref{fig:app_failure_taxonomy} summarizes the diagnostic
categories across L1--L3, linking each evaluation level to
its constituent checks and failure modes.

\subsection{L1: Structural Quality}
\label{app:structural}

L1 combines presentation object structure, rendered
text geometry, and asset properties to detect structural
defects affecting content visibility and usability.
Table~\ref{tab:app_l1_diagnostic_definitions} groups the checks under
overflow, overlap, layout, asset integrity, and editability.
Table~\ref{tab:app_l1_taxonomy} gives the base coefficient for each
penalty group. For example, nested-card spacing belongs to layout
and uses the craft and assets coefficient. A critical slide failure
sets the slide score to zero.

\begin{table}[ht]
\centering
\small
\caption{\textbf{L1 penalty groups and base penalties.}
Each coefficient is multiplied by severity and affected-area
weight before aggregation; critical slide failures receive a zero slide score.}
\label{tab:app_l1_taxonomy}
\setlength{\tabcolsep}{3pt}
\renewcommand{\arraystretch}{1.2}
\begin{tabular}{@{}p{0.28\linewidth}p{0.58\linewidth}r@{}}
Penalty group & Examples & Base \\
\shline
Overflow
& Canvas, nested-card, card-text, table-text,
and footer-boundary overflow & 0.45 \\
Overlap
& Hidden text, partial occlusion, text collision,
and harmful fill overlap & 0.45 \\
Craft and assets
& Image distortion, low effective resolution,
and inadequate spacing & 0.08 \\
Orphan wrapping
& Isolated final characters and defective wrapping
& 0.04 \\
Delivery defects
& Residual editing prompts and undecodable
embedded images & 0.20 \\
Editability
& Insufficient editable content, including
rasterized content & 0.30 \\
Critical slide failure
& Empty or fallback-content slides & \textemdash \\
\end{tabular}
\end{table}

The detector uses object ownership, containment, and drawing order to distinguish intentional layering, such as text placed over a card background, from overlaps in which a foreground object obscures text. To assess effective image resolution, it compares the pixel dimensions of the visible portion of each image with its displayed size on the slide.

\paragraph{Geometric Detection and Severity Assignment.}

For finding $i$, let $b_i$ denote its base coefficient,
$m_i$ its checker-specific severity, $A_i$ the affected
object area, and $A_B$ the reference body area.
The initial normalized penalty is

\begin{equation}
\pi_i=b_i m_i a_i,\qquad
a_i=\operatorname{clip}
\left(2\sqrt{A_i/A_B},0.6,1\right).
\end{equation}

Severity is determined by geometric or asset measurements,
with a minimum of 0.25 for confirmed overflow and
overlap defects.
For findings involving multiple objects, the smallest
available implicated object area is used.
Findings without valid area information and whole-slide
editability defects receive an area weight of one.

\paragraph{Penalty Computation and Deduplication.}

Findings are first sorted by initial penalty.
When multiple structural checks identify the same affected
object, only the highest-penalty finding contributes
to the score; overlapping findings remain as
diagnostic evidence.

Within each checker, retained penalties are sorted
in descending order and geometrically discounted
by a factor of 0.6.
For slide $j$ and checker $c$, let $\pi_{jc,(r)}$
denote the retained normalized penalties in descending
order, with $n_{jc}$ retained findings.
The cumulative penalty in score points is
\begin{equation}
p_j=100\sum_c\sum_{r=1}^{n_{jc}}
0.6^{r-1}\pi_{jc,(r)}.
\end{equation}
The slide-level structural score is
\begin{equation}
v_j=\begin{cases}
0, & \text{critical slide failure},\\
100-\min(p_j,80), & \text{otherwise}.
\end{cases}
\tag{\ref{eq:l1_slide_score}}
\end{equation}

Ordinary slides retain a minimum score of 20,
while critically failed empty or fallback-content
slides receive zero.
The discount limits repeated penalties from
similar defects while preserving the most
severe findings.

\paragraph{Worst-Slide-Aware Aggregation.}

Let $N$ be the number of slides,
$K=\max(1,\lfloor0.2N\rfloor)$,
and $v_{(1)}\leq\cdots\leq v_{(N)}$
the sorted slide scores.
The deck-level structural score is

\begin{equation}
S_1(\mathcal{P})=
\frac{1}{2N}\sum_{j=1}^{N}v_j+
\frac{1}{2K}\sum_{r=1}^{K}v_{(r)}.
\end{equation}

This aggregation combines the overall slide mean
with the mean of the lowest-scoring 20\% of slides,
emphasizing severe local defects.
For example, a ten-slide deck with nine slides
scoring 100 and one scoring 20 has a mean of 92
and a worst-two-slide mean of 60, yielding $S_1(\mathcal{P})=76$.

\subsection{L2: Content Reliability}
\label{app:content}

The five verification modules contribute to three scoring dimensions.
Instruction following (L2c) measures intent satisfaction. Numerical fidelity
(L2a), source faithfulness (L2b), and external fact verification (L2d)
measure factuality. L2e measures intra- and cross-slide organization.

\paragraph{L2a: Numerical Fidelity.}
Numerical verification is performed within the L2b
claim-verification pipeline.
Table data rows and numerical statements with
same-slide labels are extracted as numerical candidates
and checked against source data and permitted derived
values, accounting for units and tolerances.
Potential numerical contradictions are confirmed as
errors only after contextual review.
Let $n_{\mathrm{match}}$ denote matched values and
$n_{\mathrm{error}}$ confirmed numerical errors.
The numerical matching rate is

\begin{equation}
s_a=\frac{n_{\mathrm{match}}}{n_{\mathrm{match}}+n_{\mathrm{error}}}.
\end{equation}

When no eligible numerical values are available, the numerical
check is inapplicable. Numerical verification considers entities, units,
time periods, and source definitions.
Unresolved values are not automatically counted as
errors, and duplicate evidence of the same underlying
error is removed before aggregation.

\paragraph{L2b: Source Faithfulness.}
L2b decomposes slide text into individual claims
and checks them against source materials.
Claims are classified as supported, unsupported
factual additions, contradictions, or insufficiently
contextualized statements.
Potential contradictions undergo additional verification.
Source faithfulness is defined as

\begin{equation}
s_b=
\frac{n_{\mathrm{support}}}
{n_{\mathrm{support}}+
n_{\mathrm{unsupported}}+
n_{\mathrm{contradict}}}.
\end{equation}

Non-scored and insufficient-context claims are excluded
from the denominator.

\paragraph{L2c: Instruction Following.}

L2c decomposes the task request into verifiable
requirements.
Deterministic conditions, such as slide count and
keyword presence, are checked locally, while semantic
requirements, including topic coverage and visual
placeholders, are evaluated using task-grounded~evidence.

Requirement completion $c_i\in[0,1]$ is obtained
from a normalized five-point rating or a supported
completion label.
Ordinary requirements receive a base weight of one,
while explicitly high-priority requirements receive two.
Repeated requirements receive additional weight:

\begin{equation}
\begin{aligned}
\omega_i&=\beta_i\min\{1.5,1+0.25(r_i-1)\},\\
I&=\frac{\sum_i\omega_i c_i}{\sum_i\omega_i},
\end{aligned}
\end{equation}

where $\beta_i$ is the priority base weight and $r_i$ is
the occurrence count of requirement $i$. The sums include
only verifiable requirements; if none are applicable, the
intent dimension is excluded from aggregation.
Evaluation follows the intended meaning of each
requirement, distinguishing content generation from
placeholder reservation.

\paragraph{L2d: External Fact Verification.}

External fact verification separates retrieval
from judgment.
A web-retrieval tool performs web search and
page retrieval, while model API calls extract
candidate facts, evaluate evidence, review potential
errors, and determine error groups and severity.

Claims are classified as supported, unresolved, or confirmed errors. Inconclusive or partial evidence leaves a claim unresolved and contributes to the evidence-gap penalty \(G\). Confirming an error requires public evidence of a contradiction or misattribution. Repeated instances of the same error incur only the largest penalty. Penalties for errors with a common cause are summed up to eight points per group, then added across independent groups.

Error severity is categorized as minor (1--2 points),
substantive (3--4 points), or central (5--8 points).

Let $E$ denote the accumulated confirmed-error
penalty. The external factuality score is

\begin{equation}
s_d=\frac{\max(0,100-E-G)}{100},
\end{equation}

where the evidence-gap penalty is

\begin{equation}
G=\min\left(
10,\,
10\frac{
\sum_{i\in\mathcal{U}}
\eta_i\nu_i\max(0.1,g_i\xi_i)
}{
\sum_{i\in\mathcal{F}}\eta_i\nu_i
}
\right).
\end{equation}

The denominator sums the weights of all claims requiring external verification
in $\mathcal{F}$. Each weight reflects the claim's importance $\eta_i$ and
need for external support $\nu_i$. For unresolved claims in $\mathcal{U}$,
the numerator adjusts these weights for gap magnitude $g_i$ and retrieval
adequacy $\xi_i$. Importance takes values of 1, 2, or 3, and the remaining
factors take values of 0, 0.5, or 1. A zero denominator yields $G=0$.

\paragraph{L2e: Content Organization.}

L2e evaluates content organization within and
across slides.
Within-slide checks cover redundancy, semantic
contradictions, and information load.
Cross-slide checks assess narrative ordering,
repetition, numerical and factual consistency,
and coherence.

Let $d_j$ denote the accumulated within-slide
defect burden on slide $j$, and $X$ the deduplicated
cross-slide defect burden.
The aggregation is

\begin{equation}
\begin{aligned}
O_{\mathrm{intra}}&=\frac{1}{N}\sum_{j=1}^{N}
[1-\min(1,d_j)],\\
O_{\mathrm{cross}}&=\max\left(
0,1-\frac{X}{\max(2,0.25N)}
\right).
\end{aligned}
\end{equation}

The organization score is
$O=(O_{\mathrm{intra}}+O_{\mathrm{cross}})/2$ for
multi-slide decks and $O=O_{\mathrm{intra}}$ for single-slide decks.

\paragraph{Evidence States and Shared Penalty Budget.}

Let $I$ denote intent satisfaction, $F$ factuality,
and $O$ content organization. Factuality averages the
applicable numerical, source-faithfulness, and external
verification scores:
\begin{equation}
F=\frac{1}{|\mathcal{J}_F|}\sum_{u\in\mathcal{J}_F}s_u,
\qquad \mathcal{J}_F\subseteq\{a,b,d\}.
\end{equation}
If $\mathcal{J}_F$ is empty, factuality is inapplicable.
For the applicable dimensions
$\mathcal{K}_{\mathcal{P}}\subseteq\{I,F,O\}$, with normalized
scores $s_k\in[0,1]$, the shared penalty budget is
\begin{equation}
S_2(\mathcal{P})=100\max\left(
0,\;1-\sum_{k\in\mathcal{K}_{\mathcal{P}}}(1-s_k)
\right).
\tag{\ref{eq:l2_score}}
\end{equation}
Here $s_I=I$, $s_F=F$, and $s_O=O$.
Inapplicable dimensions incur neither penalties nor rewards.

\subsection{L3: Visual Quality}
\label{app:visual}

L3 evaluates the effectiveness of visual design
in communicating presentation content, accounting
for each slide's communicative role and visual intent.
The evaluator identifies covers, agendas, section
transitions, analytical slides, and closing slides,
applying role-appropriate visual criteria.

Seven slide-level dimensions assess theme adaptation,
composition and alignment, information hierarchy,
color harmony, template dependence, visual expression,
and typography.
Three deck-level dimensions assess narrative flow,
visual consistency, and audience fit.

Table~\ref{tab:app_visual_contract} summarizes the
evaluation criteria.

\begin{table}[ht]
\centering
\small
\caption{\textbf{L3 visual dimensions
and evidence criteria.}}
\label{tab:app_visual_contract}
\setlength{\tabcolsep}{4pt}
\renewcommand{\arraystretch}{1.2}
\begin{tabular}{@{}p{0.34\linewidth}p{0.62\linewidth}@{}}
Dimension & Evidence criteria \\
\shline
Theme adaptation
& Fit between visual style,
task topic, and presentation~context. \\
Composition and alignment
& Layout organization, alignment,
and observable spatial conflicts. \\
Information hierarchy
& Heading structure, visual focus,
and information priority. \\
Color harmony
& Palette relationships, visual intensity,
and overall harmony. \\
Template dependence
& Adaptation of reused templates
to the specific slide~content. \\
Visual expression
& Effectiveness of images, icons,
and diagrams in conveying relationships. \\
Typography
& Text readability, hierarchy,
and background interference. \\
Narrative flow
& Slide ordering, information progression,
and repetition. \\
Visual consistency
& Coherence and appropriate variation
across slides. \\
Audience fit
& Suitability of content and presentation
for the intended audience. \\
\end{tabular}
\end{table}

\paragraph{Evidence Verification and Hybrid Scoring.}

The visual evaluator produces localized positive
and negative evidence with reason codes,
severity, and scope.
Evidence must correspond to concrete,
observable design properties and is deduplicated
before scoring.

Positive evidence has strengths of 0.5 or 1.0.
Each dimension has a baseline score of three
and can receive up to two additional points.
We weight the dimensions by slide role, then combine the weighted mean
of slide scores (75\%) with the weighted mean of the lowest quartile
(25\%). Combining this slide-level score with the applicable deck-level
components gives the overall positive visual quality score $Q$.
The design reward is

\begin{equation}
H(\mathcal{P})=0.4\times50(Q-3).
\end{equation}

Since $Q$ ranges from 3 to 5, $50(Q-3)$ ranges from 0 to 100.
The factor $0.4$ limits the reward to 40 points above the 60-point baseline.

For negative evidence $e$, the penalty is the
product of type weight $t_e$, severity $m_e$,
and scope $u_e$.
The type weight is ordinarily one, or 0.5 for
generic-template defects.
Severity takes values of 0.5, 1, or 2,
while scope takes values of 1, 1.25, or 1.5.
For the deduplicated scored negative evidence
set $\mathcal{E}^{-}$, the visual defect penalty is

\begin{equation}
D(\mathcal{P})=\frac{5}{N}
\sum_{e\in\mathcal{E}^{-}}t_em_eu_e.
\end{equation}

Here, $N$ is the number of slides in the deck. Dividing by $N$ gives
the mean weighted defect burden per slide. With a factor of 5, one
unit-weight defect per slide on average reduces the deck score by five points.

Before whitespace deductions, the judge-only visual
quality score is

\begin{equation}
S_3^{\mathrm{judge}}(\mathcal{P})=60+H(\mathcal{P})-D(\mathcal{P}).
\label{eq:l3_judge_score}
\end{equation}

The scoring scheme uses a baseline of 60,
rewarding concrete design strengths and
penalizing defects according to severity,
scope, and type.

\paragraph{Independent Whitespace Detection.}

Excessive whitespace is evaluated by an independent
detector with local area validation.
The measured quantity is the union area of
verified defective blank regions relative to the
reference body area, accounting for slide roles
and intentionally reserved~placeholders.

For the defective whitespace ratio $a_j^{\mathrm{ws}}$
on slide $j$, the penalty is

\begin{equation}
d_j^{\mathrm{ws}}=30\operatorname{clip}
\left(
\frac{a_j^{\mathrm{ws}}-0.08}{0.35-0.08},
0,1
\right).
\end{equation}

Small gaps can be flagged even in otherwise well-designed
slides, so we apply no deduction when the verified defective
area covers at most 8\% of the reference body area. At 35\%,
roughly one third of the usable layout is affected, and the
single-slide deduction reaches its cap of 30 points.
Between these scoring anchors, the deduction grows linearly
with the affected area.

Let $\mathcal{J}_W$ denote the eligible slide set,
$N_W=|\mathcal{J}_W|$, and
$K_W=\max(1,\lfloor0.2N_W\rfloor)$.
The deck-level whitespace penalty combines the
mean and top-20\% slide penalties:

\begin{equation}
W(\mathcal{P})=
\frac{1}{2N_W}\sum_{j\in\mathcal{J}_W}d_j^{\mathrm{ws}}+
\frac{1}{2K_W}\sum_{r=1}^{K_W}d_{[r]}^{\mathrm{ws}},
\end{equation}

where $d_{[1]}^{\mathrm{ws}}\geq d_{[2]}^{\mathrm{ws}}\geq\cdots$.
If all slides are exempt, $W(\mathcal{P})=0$.

The visual quality score combines design rewards, visual
defect penalties, and excessive whitespace penalties:

\begin{equation}
S_3(\mathcal{P})=60+H(\mathcal{P})-D(\mathcal{P})-W(\mathcal{P}).
\tag{\ref{eq:l3_score}}
\end{equation}

The reported score is bounded to $[0,100]$ after aggregation.
For multi-slide decks, covers, agendas,
section transitions, and closing slides
are eligible for whitespace exemptions,
while other slides are assessed according
to their communicative roles.
Single-slide decks remain eligible.

\subsection{Score Aggregation}

Cross-level scoring applies evidence-based
deduplication.
L1 and L3 penalize the same defect consequence
on the same object or region only once,
while retaining independent findings.
Deduplication is also applied between the
visual evaluator and the whitespace detector.

For a fully evaluated, L0-valid deck,
the overall score is

\begin{equation}
S_{\mathrm{total}}(\mathcal{P})=\sum_{i=1}^{3}w_i S_i(\mathcal{P}),
\tag{\ref{eq:overall_score}}
\end{equation}
where $(w_1,w_2,w_3)=(0.35,0.30,0.35)$.
L0-invalid outputs receive zero L1--L3 and Overall scores.

\bigskip
\subsection{Evaluation Hyperparameters}
\label{app:hyperparameters}

\paragraph{Visual Quality Weights.}
The L3 evaluator assesses slide-level visual quality
across the seven slide-level dimensions in Table~\ref{tab:app_visual_contract}.
Dimension weights vary by slide role to reflect
different design priorities.
Table~\ref{tab:app_role_weights} reports the
role-specific weights, each summing to one.

For standard multi-slide presentations with explicit
context, the overall positive-quality score combines
slide quality, narrative flow, visual consistency,
and audience fit with weights of
0.70, 0.12, 0.10, and 0.08, respectively.
Single-slide and context-dependent evaluations
follow the rubric's applicability rules.

\medskip
\noindent\begin{minipage}{\columnwidth}
\begingroup
\centering
\footnotesize
\setlength{\tabcolsep}{2pt}
\renewcommand{\arraystretch}{1.12}
\captionof{table}{\textbf{Role-specific visual quality weights.}
TA (theme adaptation),
CA (composition and alignment),
IH (information hierarchy),
CH (color harmony),
TD (template dependence),
VE (visual expression),
TY (typography).
Each row sums to one.}
\label{tab:app_role_weights}

\renewcommand{\arraystretch}{1.2}
\begin{tabular*}{\linewidth}{@{\extracolsep{\fill}}lrrrrrrr@{}}
Slide role
& TA
& CA
& IH
& CH
& TD
& VE
& TY \\
\shline
Cover             & 0.10 & 0.22 & 0.14 & 0.18 & 0.06 & 0.16 & 0.14 \\
Agenda            & 0.06 & 0.24 & 0.24 & 0.12 & 0.06 & 0.10 & 0.18 \\
Section           & 0.10 & 0.22 & 0.12 & 0.18 & 0.06 & 0.16 & 0.16 \\
Statement         & 0.06 & 0.22 & 0.26 & 0.12 & 0.06 & 0.10 & 0.18 \\
Explanation       & 0.06 & 0.22 & 0.24 & 0.10 & 0.06 & 0.14 & 0.18 \\
Data              & 0.04 & 0.20 & 0.22 & 0.08 & 0.06 & 0.26 & 0.14 \\
Process structure & 0.04 & 0.24 & 0.22 & 0.06 & 0.06 & 0.24 & 0.14 \\
Comparison        & 0.04 & 0.24 & 0.22 & 0.06 & 0.06 & 0.24 & 0.14 \\
Case scene        & 0.04 & 0.20 & 0.20 & 0.12 & 0.06 & 0.24 & 0.14 \\
Closing           & 0.08 & 0.22 & 0.24 & 0.14 & 0.06 & 0.10 & 0.16 \\
Appendix          & 0.02 & 0.24 & 0.26 & 0.06 & 0.06 & 0.14 & 0.22 \\
\end{tabular*}
\endgroup

\end{minipage}

\onecolumn
\subsection{Fine-Grained Diagnostic Criteria}
\label{app:diagnostic_criteria}
\begingroup
\footnotesize
\setlength{\tabcolsep}{4pt}
\renewcommand{\arraystretch}{1.12}
\setlength{\LTcapwidth}{\textwidth}
\setlength{\LTpre}{6pt}
\setlength{\LTpost}{8pt}

\renewcommand{\arraystretch}{1.2}
\begin{longtable}{@{}
  >{\raggedright\arraybackslash}p{0.17\textwidth}
  >{\raggedright\arraybackslash}p{0.21\textwidth}
  >{\raggedright\arraybackslash}p{\dimexpr0.62\textwidth-4\tabcolsep\relax}@{}}
\caption{\textbf{L1 structural quality diagnostics.}
Items are grouped by scoring dimension, with a separate rule for critical slide failures.
Checks use object structure, drawing order, and slides rendered with the original
fonts to assess visible defects while accounting for intentional cropping and
layering.}\label{tab:app_l1_diagnostic_definitions}\\
Scoring dimension & Diagnostic item & Criterion \\
\shline
\endfirsthead
\multicolumn{3}{@{}l}{\textbf{Table~\thetable.} L1 structural quality diagnostics (continued).}\\
Scoring dimension & Diagnostic item & Criterion \\
\shline
\endhead
\hline
\multicolumn{3}{@{}r}{\emph{Continued on the next page}}\\
\endfoot
\endlastfoot
\textbf{Overflow} & Canvas overflow & The visible portion of an object extends beyond the slide boundary. \\*
 & Nested-card overflow & A nested card extends beyond its parent card. \\*
 & Card-text overflow & Rendered glyphs cross the edge of the card that contains the text. \\*
 & Table-text overflow & Rendered rows or cells show text overflowing the table~boundary. \\*
 & Footer crosses card boundary & A footer or source note crosses a card boundary. \\
\addlinespace[3pt]
\textbf{Overlap} & Hidden text & A foreground object covers text completely or almost completely. \\*
 & Partial occlusion & A foreground object visibly covers some text lines or glyphs. \\*
 & Text collision & Visible text intersects other content in a way that impairs reading. \\*
 & Harmful fill overlap & Overlapping filled objects interfere with content. \\
\addlinespace[3pt]
\textbf{Layout} & Insufficient nested-card spacing & The measured gap between a parent card and its child card is too small. \\*
 & Orphan wrapping & A single character or very short fragment is stranded on the final line of a~paragraph. \\
\addlinespace[3pt]
\textbf{Asset integrity} & Image distortion & After accounting for cropping, the aspect ratio of the visible source image differs from that of its display frame. \\*
 & Low effective resolution & The visible pixel count is too low for the displayed size, leaving insufficient image detail. \\*
 & Image decoding failure & An embedded image fails to decode or contains a visible checkerboard pattern that mimics transparency. \\*
 & Residual placeholders & The slide retains leftover editing prompts, default placeholder text, or debugging content. \\
\addlinespace[3pt]
\textbf{Editability} & Insufficient editable objects & Text, charts, or tables are no longer editable. \\*
 & Full-slide rasterization & Image coverage and text layering show that the slide content has been flattened into an image. \\
\hline
\textbf{Critical rule} & Critical slide failure & The slide is empty or shows only a generation-failure message; its score is set to zero. \\
\end{longtable}

\par\addvspace{12pt}
\renewcommand{\arraystretch}{1.2}
\begin{longtable}{@{}
  >{\raggedright\arraybackslash}p{0.135\textwidth}
  >{\raggedright\arraybackslash}p{0.15\textwidth}
  >{\raggedright\arraybackslash}p{0.19\textwidth}
  >{\raggedright\arraybackslash}p{\dimexpr0.525\textwidth-6\tabcolsep\relax}@{}}
\caption{\textbf{L2 content reliability diagnostics.}
Items are grouped by scoring dimension and verification module.
The five modules check whether the slides meet the user's requirements, present accurate information, and organize content coherently.}
\label{tab:app_l2_diagnostic_definitions}\\
Scoring dimension & Module & Diagnostic item & Criterion \\
\shline
\endfirsthead
\multicolumn{4}{@{}l}{\textbf{Table~\thetable.} L2 content reliability diagnostics (continued).}\\
Scoring dimension & Module & Diagnostic item & Criterion \\
\shline
\endhead
\hline
\multicolumn{4}{@{}r}{\emph{Continued on the next page}}\\
\endfoot
\endlastfoot
\textbf{Intent satisfaction} & \textbf{L2c Instruction following} & Incomplete semantic or visual requirement & The slides only partly meet, or omit, a requirement about content, language, audience, or visual design. The model compares the slides with the request and attachments to identify what is missing. \\*
 &  & Missing required wording & The slides omit wording the user required. If the user lists alternatives, any one of them is sufficient. \\*
 &  & Missing required element & A chart, table, image, or speaker note that the user requested is missing. \\*
 &  & Insufficient image coverage & Too few slides contain images that help explain their content. The model checks each slide covered by the request. \\*
 &  & Prohibited wording & The slides contain a word or phrase the user explicitly ruled out. \\*
 &  & Incorrect slide count & The deck has more or fewer slides than the request allows. \\
\hline
\textbf{Factuality} & \textbf{L2a Numerical fidelity} & Numerical verification & The model checks metric values and table entries against the source. If values differ, it distinguishes targets from actual results and checks the slide and source passage to ensure the figures are comparable. \\
 & \textbf{L2b Source faithfulness} & Unsupported factual claim & The slide presents a claim as fact, but the source neither states it nor provides enough information to infer it. \\*
 &  & Source contradiction & The slide and the source give conflicting accounts of the same subject for the same period and reporting definition. The model verifies the conflict and cites the relevant source passage. \\
 & \textbf{L2d External fact verification} & Confirmed external error & Public evidence contradicts the claim or shows that the slide credits the wrong source. The penalty depends on severity. If the same error recurs, only the largest penalty applies. \\*
 &  & External evidence gap & The available evidence leaves the claim unresolved or supports only part of it. This incurs an evidence-gap penalty. \\
\hline
\textbf{Content organization} & \textbf{L2e Within-slide organization} & Within-slide information overload & The slide contains too much text or too many lines for its role. The count excludes recurring headers, footers, and page numbers. \\*
 &  & Insufficient within-slide information & The slide contains less text than its role requires. Covers, section dividers, and content slides have different minimums. \\*
 &  & Within-slide repetition & Two passages on the same slide repeat substantially the same text. Recurring elements such as headers and footers are excluded. \\*
 &  & Within-slide contradiction & Two statements on the same slide give incompatible facts, assumptions, or conclusions about the same subject. The model identifies both passages. \\
 & \textbf{L2e Cross-slide organization} & Sections out of order & The sections appear in a different order from the one indicated by the agenda, section numbers, or section opening slides. \\*
 &  & Cross-slide numerical conflict & Different slides report conflicting numbers. Before flagging them, the model checks that they refer to the same entity, metric, period, and reporting definition. \\*
 &  & Cross-slide claim conflict & Two slides make claims that cannot both be true. The model checks that the claims apply to the same circumstances and cites both passages. \\*
 &  & Cross-slide repetition & One slide repeats most of another slide's main content. For recaps, summaries, and navigation slides, the model considers whether the repetition serves its purpose. \\*
 &  & Cross-slide logical discontinuity & The sequence of slides or an unclear reference makes the argument hard to follow. For example, a slide refers back to a point that never appeared, or the order of a conclusion and its supporting analysis obscures their logical~connection. \\
\end{longtable}

\par\addvspace{12pt}
\renewcommand{\arraystretch}{1.2}
\begin{longtable}{@{}
  >{\raggedright\arraybackslash}p{0.09\textwidth}
  >{\raggedright\arraybackslash}p{0.15\textwidth}
  >{\raggedright\arraybackslash}p{0.21\textwidth}
  >{\raggedright\arraybackslash}p{\dimexpr0.55\textwidth-6\tabcolsep\relax}@{}}
\caption{\textbf{L3 visual quality diagnostics.}
Items are grouped by scope and scoring dimension. Slide- and deck-level
criteria identify visual evidence, with positive items marked explicitly.
Excessive whitespace is assessed separately by an independent detector.}
\label{tab:app_l3_diagnostic_definitions}\\
Scope & Scoring dimension & Diagnostic item & Criterion \\
\shline
\endfirsthead
\multicolumn{4}{@{}l}{\textbf{Table~\thetable.} L3 visual quality diagnostics (continued).}\\
Scope & Scoring dimension & Diagnostic item & Criterion \\
\shline
\endhead
\hline
\multicolumn{4}{@{}r}{\emph{Continued on the next page}}\\
\endfoot
\endlastfoot
Slide & \textbf{Theme adaptation} & Style--topic mismatch & The visual tone is clearly at odds with the subject, such as playful illustrations on a serious conclusions slide. \\*
 & & Style reinforces the theme (positive) & Layout, typography, or asset choices fit the theme and support the slide's tone or communicative purpose. \\
\addlinespace[3pt]
Slide & \textbf{Composition and alignment} & Uneven container padding & Tight or uneven spacing between content and its container impairs reading or visual~grouping. \\*
 & & Local layout disorder & Crowding or a lack of common anchors makes the relationships among labels, graphics, and text difficult to read. \\*
 & & Misaligned containers or columns & Comparable containers or columns are visibly offset along an edge they should share. Compare corresponding edges. \\*
 & & Misaligned card number block & A distinct number block with its own fill or border is visibly off the card's vertical center. \\*
 & & Misaligned ordered-list marker & A list number sits visibly high or low relative to the first text line, obscuring their association. \\*
 & & Misaligned unordered-list marker & A bullet or arrow sits visibly high or low relative to the first text line, obscuring the item grouping. Candidates undergo geometric verification. \\*
 & & Misaligned elements in parallel cards & Titles, numbers, values, labels, or first lines in equivalent positions are visibly offset across parallel cards. \\*
 & & Spatial emphasis (positive) & Visual weight, spacing, or intentional whitespace guides attention, clarifies priorities, or establishes a reading rhythm. \\
\addlinespace[3pt]
Slide & \textbf{Information hierarchy} & Redundant title & The same title or theme phrase appears at two levels, with the later instance serving no navigational or grouping purpose. A general heading may introduce distinct subsections. \\*
 & & Repeated content & Different areas restate the same point with little additional information. \\*
 & & Disordered information & Hierarchy, sequence, or grouping obscures the relationships among points. \\*
 & & Structure reveals relationships (positive) & Hierarchy, grouping, or sequence makes priorities, progression, or comparisons immediately visible. \\
\addlinespace[3pt]
Slide & \textbf{Color harmony} & Incoherent palette & Clashing hues or competing roles for primary, secondary, and accent colors obscure information distinctions. \\*
 & & Misused color intensity & Saturation, lightness, or opacity makes the slide harsh, muddy, or difficult to~parse. \\*
 & & Poor color finish & Color combinations or overlays give the slide a muddy or coarse appearance. \\*
 & & Color clarifies relationships (positive) & Primary, secondary, and accent colors serve distinct roles and communicate emphasis or content relationships. \\
\addlinespace[3pt]
Slide & \textbf{Template dependence} & Generic template & The main layout and content slots would work almost unchanged with an unrelated topic. \\*
 & & Generic decoration & Decoration has little visible connection to the current content, theme, or narrative and could carry over unchanged to another topic. \\*
 & & Content-shaped layout (positive) & The layout expresses relationships specific to this content and would lose its organizing logic with an unrelated topic. \\
\addlinespace[3pt]
Slide & \textbf{Visual expression} & Inappropriate image use & An image has little relation to the content, or cropping removes details needed to understand it. \\*
 & & Icon quality issue & An icon has an inaccurate meaning, or inconsistent icon styles impair understanding or visual unity. \\*
 & & Distracting decoration & Decorative or background elements compete with the main text or diagrams and distract from or obscure them. \\*
 & & Missing required visualization & A requested image or a graphic needed to communicate the main content is absent. Task-specified image placeholders are allowed. \\*
 & & Unsuitable visualization form & The chart or diagram form obscures the quantities, trends, sequence, hierarchy, or comparisons it should convey. \\*
 & & Visibly misleading visualization & The visual encoding or labeling suggests an incorrect magnitude, sequence, relationship, or conclusion. \\*
 & & Graphic conveys key meaning (positive) & An image, chart, or diagram communicates a relationship, piece of evidence, or context that is harder to convey in text alone. \\
\addlinespace[3pt]
Slide & \textbf{Typography} & Low legibility & Specific text is visibly hard to read because of its glyphs, line breaks, or unclear visual~hierarchy. \\*
 & & Background interference & Background color, pattern, or texture visually interferes with a specific text~region. \\*
 & & Expressive type system (positive) & Type size, weight, line spacing, and emphasis establish a clear hierarchy and rhythm that support the content's tone. \\
\addlinespace[3pt]
Deck & \textbf{Narrative flow} & Cross-slide repetition & Multiple slides restate substantially the same information or structure without new evidence, development, or progression. \\*
 & & Narrative discontinuity & The opening, sequence, transitions, or closing contains a gap or jump that makes the argument difficult to follow. \\*
 & & Deliberate progression (positive) & The opening establishes the problem, the slides or sections develop it, and the closing responds to the earlier argument. \\
\addlinespace[3pt]
Deck & \textbf{Visual consistency} & Media-style drift & Image, illustration, or icon styles change across slides without a clear narrative~purpose. \\*
 & & Section style break & Visual language shifts abruptly between sections without a content-driven rationale or shared design features. \\*
 & & Boundary slides disconnected & The cover, section dividers, or closing slides lack recognizable links to the body slides in typography, palette, components, or motifs. \\*
 & & Palette drift & Primary, secondary, or accent colors shift across slides without a clear purpose, weakening palette recognition. \\*
 & & Background lightness shifts & Unmotivated shifts between light and dark backgrounds interrupt visual~continuity. \\
Deck & \textbf{Visual consistency} (cont.) & Design-system drift & Grids, type hierarchies, or component styles vary across slides, though the overall system remains recognizable. \\*
 & & Fragmented visual system & Conflicting styles recur across typography, assets, color, lightness, or components, leaving no recognizable shared visual system. \\*
 & & Recognizable visual identity (positive) & Shared grids, typography, assets, or color relationships sustain one identity across sections, covers, and closing slides. \\
\addlinespace[3pt]
Deck & \textbf{Audience fit} & Audience or goal mismatch & The theme, depth, tone, or visual treatment is unsuitable for the stated audience or presentation goal. \\*
 & & Missing decision information & The deck lacks key information its intended audience needs to make a judgment, compare options, or act. \\*
 & & Fit to stated goal (positive) & Content depth, visual tone, and key information work together to serve the stated audience and goal. \\
\addlinespace[3pt]
Independent & \textbf{Excessive whitespace} & No excessive whitespace detected & No large contiguous empty region meets the defect criteria. The whitespace penalty is zero. \\*
 & & Underfilled container & A card, panel, or table contains a large empty region. This includes a substantial gap that extends to a card's inner bottom edge and could be removed by shortening the card. \\*
 & & Global imbalance & A large contiguous void over roughly half the slide or one quadrant disrupts the overall balance. \\*
 & & Bottom void & The main content ends well before the protected footer area, leaving a conspicuous continuous band of whitespace. \\*
 & & Column imbalance & Uneven height or content across parallel regions leaves a large contiguous void in one or more columns. \\
\end{longtable}

\endgroup

\raggedbottom
\twocolumn[{
\begin{minipage}{\textwidth}
\section{Quantitative Results and Diagnostic Analysis}
\label{app:additional}

\subsection{Results by Task Attributes}

\begingroup
\centering
\small
\setlength{\tabcolsep}{3pt}
\captionsetup{skip=2pt}
\captionof{table}{\textbf{Results by task attributes.}
Overall uses weights $(0.35,0.30,0.35)$ for L1--L3. Tasks denotes the number of distinct
tasks, and L0 Pass/Total reports L0 Pass counts (and rates) out of all outputs. Bold marks the highest score per column within each attribute.}
\label{tab:app_attributes}
\renewcommand{\arraystretch}{0.99}
\begin{tabular*}{\textwidth}{@{\extracolsep{\fill}}llrrrrrr@{}}
Attribute & Group & Tasks & L0 Pass/Total (\%) & L1 & L2 & L3 & Overall \\
\shline
\multirow{3}{*}{Difficulty} & Easy & 25 & 290/300 (96.7) & 92.26 & \textbf{88.48} & 53.78 & \textbf{77.66} \\
 & Medium & 88 & \textbf{1,026/1,056 (97.2)} & \textbf{92.34} & 84.44 & \textbf{56.13} & 77.30 \\
 & Hard & 79 & 920/948 (97.0) & 89.89 & 83.17 & 54.85 & 75.61 \\
\hline
\multirow{8}{*}{Topic} & Work reports & 34 & 396/408 (97.1) & 91.65 & 85.70 & 55.44 & 77.19 \\
 & Training & 32 & 366/384 (95.3) & 90.20 & 81.70 & 53.45 & 74.79 \\
 & Technical/data & 24 & 277/288 (96.2) & 90.30 & 83.90 & 54.82 & 75.96 \\
 & Marketing & 24 & 281/288 (97.6) & 91.74 & \textbf{87.18} & \textbf{57.34} & \textbf{78.33} \\
 & Product/company & 24 & 280/288 (97.2) & 91.06 & 83.73 & 56.53 & 76.77 \\
 & Strategy & 22 & \textbf{262/264 (99.2)} & \textbf{93.22} & 85.55 & 54.69 & 77.44 \\
 & Personal/academic & 17 & 201/204 (98.5) & 91.74 & 81.62 & 55.88 & 76.15 \\
 & Policy/process & 15 & 173/180 (96.1) & 91.06 & 86.67 & 54.64 & 77.00 \\
\hline
\multirow{2}{*}{External web} & Not required & 149 & 1,730/1,788 (96.8) & 90.83 & \textbf{84.48} & 55.24 & 76.47 \\
 & Required & 43 & \textbf{506/516 (98.1)} & \textbf{93.02} & 84.32 & \textbf{55.48} & \textbf{77.27} \\
\end{tabular*}
\par
\endgroup
\vspace{3pt}
\noindent\begin{minipage}[t]{\dimexpr(\linewidth-\columnsep)/2\relax}
Table~\ref{tab:app_attributes} pools all twelve configurations (L0-invalid $=0$). Overall falls from 77.66 (easy) to 75.61 (hard), with L2 declining monotonically (88.48, 84.44, 83.17). On L0-valid decks, L1 also declines monotonically (95.44, 95.04, 92.63), as L0 failures concentrate in GPT-5.6-Luna.
\end{minipage}\hfill
\begin{minipage}[t]{\dimexpr(\linewidth-\columnsep)/2\relax}
Web-dependent tasks show a higher unconditional Overall mean (77.27 vs.\ 76.47) due to higher L0 Pass rates (98.1\% vs.\ 96.8\%), whereas on L0-valid decks they score lower on L2 (85.99 vs.\ 87.31) and Overall (78.80 vs.\ 79.03). On valid decks, personal/academic is hardest (77.29; L2: 82.84).
\end{minipage}\par\vspace{2pt}

\end{minipage}
}]

\subsection{Failure-Mode Analysis}

Table~\ref{tab:app_failure_stats} reports deck-level prevalence across 2,236 valid decks. 
By module applicability (Appendix~\ref{app:evaluation}), source faithfulness covers 257 decks with scorable source-grounded prose claims, external verification covers 1,575 decks with public claims (across all valid decks), narrative flow excludes all 242 single-slide outputs (1,994 multi-slide), template dependence exempts covers, agendas, and dividers (excluding 12 agenda-only single-slide outputs), and requirement coverage excludes two decks.

\vspace{3pt}
\noindent\begin{minipage}{\linewidth}
\centering
\footnotesize
\setlength{\tabcolsep}{3pt}
\captionsetup{skip=2pt}
\captionof{table}{\textbf{Deck-level failure prevalence.}
For each category, $n$ of $N$ evaluated decks are affected.}
\label{tab:app_failure_stats}
\renewcommand{\arraystretch}{1.02}
\begin{tabular*}{\linewidth}{@{\extracolsep{\fill}}llrr@{}}
Level & Category & $n/N$ & Rate (\%) \\
\shline
\multirow{4}{*}{L1} & Overflow & 592/2,236 & 26.5 \\
 & Overlap & 750/2,236 & 33.5 \\
 & Slide/asset & 3/2,236 & 0.1 \\
 & Craft and editability & 267/2,236 & 11.9 \\
\hline
\multirow{4}{*}{L2} & Source-faithfulness violation & 211/257 & 82.1 \\
 & Incomplete requirement coverage & 1,108/2,234 & 49.6 \\
 & Confirmed external error & 350/1,575 & 22.2 \\
 & Content conflict/logic finding & 805/2,236 & 36.0 \\
\hline
\multirow{7}{*}{L3} & Information hierarchy & 446/2,236 & 19.9 \\
 & Layout and readability & 1,867/2,236 & 83.5 \\
 & Visual system & 348/2,236 & 15.6 \\
& Narrative flow & 30/1,994 & 1.5 \\
 & Visual expression & 921/2,236 & 41.2 \\
 & Template dependence & 1,864/2,224 & 83.8 \\
 & Excessive whitespace & 1,242/2,236 & 55.5 \\
\end{tabular*}
\end{minipage}\par
\vspace{3pt}

Overlap leads L1 (33.5\%); incomplete coverage (49.6\%) and source-faithfulness violations (82.1\%) dominate L2; template dependence (83.8\%) and layout and readability (83.5\%) lead L3.

\newpage
\subsection{Correlations between Evaluation Levels}
\label{app:layer_correlations}

Across 2,236 valid decks, level scores correlate weakly (Table~\ref{tab:app_layer_correlations}, excluding L0-invalid zeros): rank correlation peaks at $\rho=0.141$ (L1--L2) and linear correlation at $r=0.185$ (L1--L3), indicating weak cross-level associations and explaining the ranking reversals in Section~\ref{sec:main_results}.

\smallskip\noindent\begin{minipage}{\linewidth}
\centering
\small
\captionsetup{skip=3pt}
\captionof{table}{\textbf{Pairwise correlations between level scores}
on 2,236 valid decks.}
\label{tab:app_layer_correlations}
\renewcommand{\arraystretch}{1.08}
\begin{tabular*}{\linewidth}{@{\extracolsep{\fill}}lrrr@{}}
Score pair & Spearman $\rho$ & Pearson $r$ & Kendall $\tau_b$ \\
\shline
L1--L2 & 0.141 & 0.114 & 0.103 \\
L1--L3 & 0.127 & 0.185 & 0.093 \\
L2--L3 & 0.122 & 0.090 & 0.082 \\
\end{tabular*}
\end{minipage}\par
\smallskip

\subsection{Fine-Grained Failure Distributions}
\label{app:fine_grained_results}

Cross-level L1--L3 deduplication removes 388 duplicate L3 visual-judge findings across 155 decks, reducing affected slides by 69 while leaving total L3 deck coverage unchanged at 2,081 (Table~\ref{tab:app_dedup_effect}).

\smallskip
\noindent\begin{minipage}{\linewidth}
\centering
\small
\captionsetup{skip=3pt}
\captionof{table}{\textbf{L3 findings before and after L1--L3 deduplication.}}
\label{tab:app_dedup_effect}
\renewcommand{\arraystretch}{1.08}
\begin{tabular*}{\linewidth}{@{\extracolsep{\fill}}lrr@{}}
Measure & Before & After \\
\shline
Slide-level visual-judge findings & 26,549 & 26,161 \\
Slides with visual-judge findings & 15,446 & 15,377 \\
Decks with any L3 finding & 2,081 & 2,081 \\
\end{tabular*}
\end{minipage}

\twocolumn[{
\begin{minipage}{\textwidth}
\centering
\captionsetup{skip=3pt}
\includegraphics[width=0.86\textwidth]{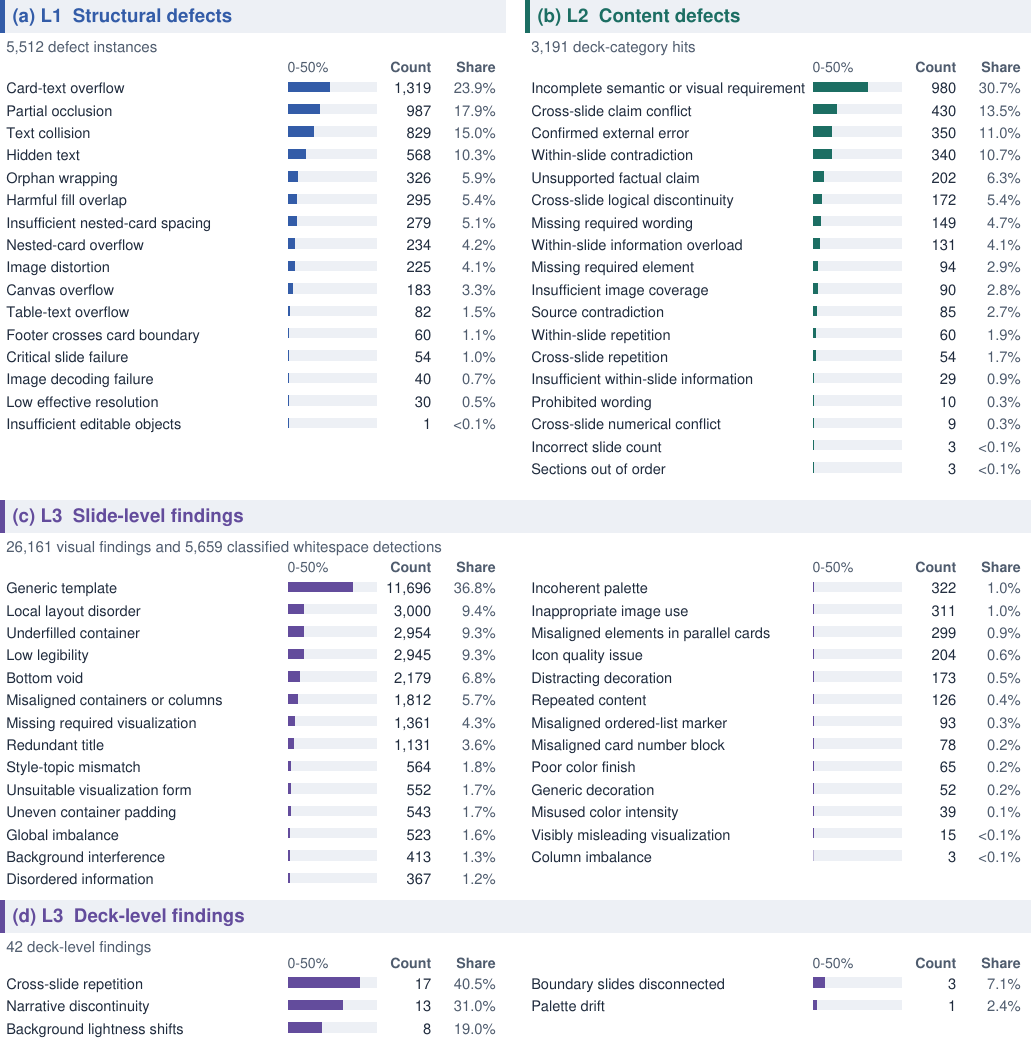}\par
\captionof{figure}{\textbf{Fine-grained distributions of evaluator findings.}
(a) L1 structural defects, (b) L2 content defects, (c) L3 slide-level
findings (31,820 total: 26,161 visual-judge plus 5,659 whitespace), and (d) L3 deck-level
findings. Bars show shares of each panel total; zero-count items are omitted. L2 counts each deck
once per exhibited category.}
\label{fig:app_failure_distributions}
\vspace{2pt}
\end{minipage}
}]

\noindent\textbf{Most Frequent Findings.}
In Figure~\ref{fig:app_failure_distributions}(a), card-text overflow, partial occlusion,
and text collision together account for 56.9\% of the 5,512 structural defects.
In Figure~\ref{fig:app_failure_distributions}(b), 980 decks partially met or missed a semantic or visual
requirement (30.7\% of all 3,191 deck--category pairs).
Generic templates dominate slide-level findings in Figure~\ref{fig:app_failure_distributions}(c) (36.8\%),
well ahead of local layout disorder (9.4\%), while in Figure~\ref{fig:app_failure_distributions}(d), 30 of
42 deck-level findings (71.4\%) concern cross-slide repetition or narrative discontinuity. Zero-count items in the $192\times 12$ run (e.g., \emph{Misaligned unordered-list marker}, \emph{Fragmented visual system} in Table~\ref{tab:app_l3_human_alignment}) are omitted; \emph{Numerical verification} (L2a) is evaluated within the L2b pipeline rather than plotted separately.

\newpage
\noindent\textbf{L2 External Evidence Gaps and Errors.}
Across all 2,236 valid decks, 1,992 score below 100 on L2, including 322 decks losing points solely from unresolved external evidence gaps rather than confirmed errors. Applying this same $S_2 < 100$ criterion sequentially in Figure~\ref{fig:diagnostic-coverage} flags 946 of the 1,108 L1-clean decks, whereas Table~\ref{tab:app_failure_stats} and Figures~\ref{fig:app_failure_distributions} and~\ref{fig:app_model_failure_heatmap} count only confirmed external errors.

\twocolumn[{
\begin{minipage}{\textwidth}
\centering
\captionsetup{skip=3pt}
\includegraphics[width=0.97\textwidth]{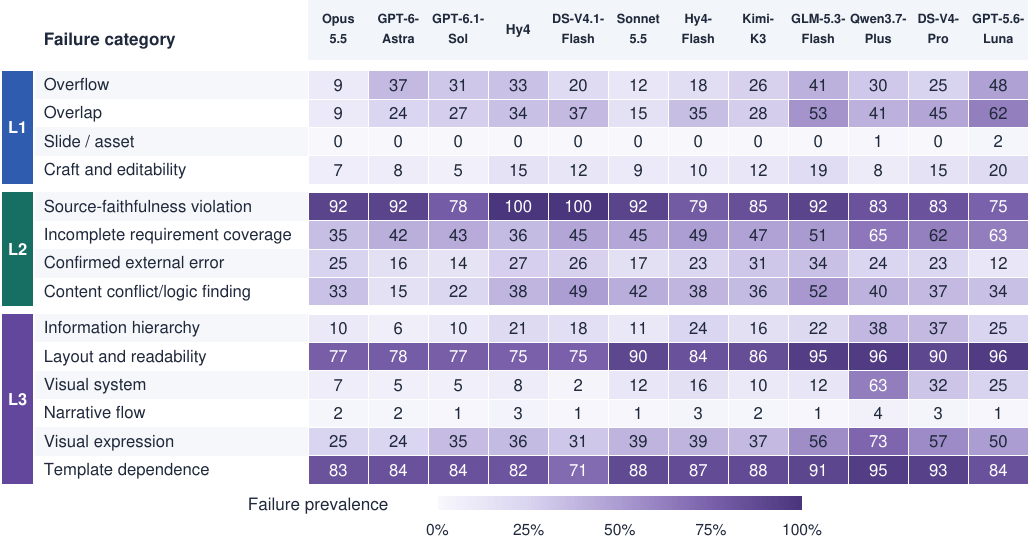}\par
\captionof{figure}{\textbf{Failure prevalence across twelve configurations} on 130 common L0-valid tasks (1,560 decks; rounded \% of eligible decks). Slide/asset groups critical slide failures and image-decoding errors; Craft and editability combines layout (orphan wrapping, insufficient nested-card spacing), image quality (distortion, low effective resolution), and editability; Layout and readability combines composition, alignment, and typography (excessive whitespace is analyzed separately in Appendix~\ref{app:whitespace_ablation}); Visual system merges theme adaptation, color harmony, and visual consistency.}
\label{fig:app_model_failure_heatmap}
\smallskip
\end{minipage}
}]

\subsection{Failure Profiles by Configuration}
Figure~\ref{fig:app_model_failure_heatmap} compares 14 failure categories
across twelve configurations on the common 130-task subset. Shared bottlenecks persist in layout and readability (75--96\%) and template dependence (71--95\%), whereas structural and semantic rates diverge sharply: overlap ranges from 9\% (Opus~5.5) to 62\% (GPT-5.6-Luna), and incomplete requirement coverage spans 35\% (Opus~5.5) to 65\% (Qwen3.7-Plus). Category profiles also explain cross-level trade-offs in Section~\ref{sec:main_results}: Qwen3.7-Plus exhibits elevated visual-system defects (63\% vs.\ 2--8\% among top-five models) and visual-expression defects (73\%), depressing L3 despite solid L1 quality; conversely, DeepSeek-V4.1-Flash-1017 leads L3 but incurs frequent content conflicts (49\% vs.\ 15\% for GPT-6-Astra), lowering L2. For source faithfulness and confirmed external errors, eligible denominators vary with generated claims; terser models such as GPT-5.6-Luna omit substantial requested content (63\% incomplete coverage) and make fewer specific claims, yielding lower deck-level violation rates despite weaker overall L2 scores.

\newpage
\subsection{Effect of Independent Whitespace Scoring}
\label{app:whitespace_ablation}
Table~\ref{tab:app_whitespace_ablation} compares judge-only L3, $S_3^{\mathrm{judge}}$ (Eq.~\ref{eq:l3_judge_score}), with final L3 after whitespace penalty $W(\mathcal{P})$, using the same deduplicated visual findings ($H(\mathcal{P})$ and $D(\mathcal{P})$) for both columns so the comparison isolates $W(\mathcal{P})$. DeepSeek-V4.1-Flash-1017 leads both (67.89, 65.52), while $W(\mathcal{P})$ moves GPT-6-Astra ahead of Opus~5.5. DeepSeek-V4-Pro ($-14.72$) and Qwen3.7-Plus ($-14.63$) drop most, whereas GPT-6-Astra and GPT-6.1-Sol shift by less than one point (GPT-5.6-Luna averages $-6.74$ on its 139 valid decks).

\smallskip
\noindent\begin{minipage}{\linewidth}
\centering
\small
\setlength{\tabcolsep}{4.5pt}
\captionsetup{skip=3pt}
\captionof{table}{\textbf{L3 with and without the whitespace penalty} across 192 tasks (L0-invalid $=0$), ordered by Final L3. Bold: column best; underline: two largest drops.}
\label{tab:app_whitespace_ablation}
\renewcommand{\arraystretch}{1.06}
\begin{tabular*}{\linewidth}{@{\extracolsep{\fill}}lrrr@{}}
Model & Judge & Final & $\Delta$ \\
\shline
DS-V4.1-Flash  & \textbf{67.89} & \textbf{65.52} & $-2.37$ \\
GPT-6-Astra    & 66.08 & 65.10 & $-0.98$ \\
Opus 5.5       & 67.72 & 64.38 & $-3.34$ \\
GPT-6.1-Sol    & 64.45 & 63.70 & $-0.76$ \\
Hy4            & 66.34 & 63.69 & $-2.65$ \\
Hy4-Flash      & 63.69 & 58.15 & $-5.55$ \\
Sonnet 5.5     & 65.08 & 55.37 & $-9.71$ \\
GLM-5.3-Flash  & 60.72 & 54.42 & $-6.31$ \\
Kimi-K3        & 63.93 & 54.00 & $-9.93$ \\
DS-V4-Pro      & 57.90 & 43.17 & \underline{$-14.72$} \\
Qwen3.7-Plus   & 54.29 & 39.66 & \underline{$-14.63$} \\
GPT-5.6-Luna   & 41.27 & 36.39 & $-4.88$ \\
\end{tabular*}
\end{minipage}

\flushbottom
\clearpage
\onecolumn
\section{Qualitative Failure Analysis}
\label{app:case_analysis}
This section connects the diagnostic categories in
Appendix~\ref{app:evaluation} to visible evidence in generated slides.
Appendix~\ref{app:additional} reports prevalence; the examples here
illustrate how individual findings are interpreted.

\subsection{Representative Cases}
\label{app:qualitative_cases}

Figure~\ref{fig:app_qualitative_cases} illustrates six
representative failures. Red boxes mark the relevant
regions in the original slide renders.

\paragraph{Structural and Content Failures.}
In the product-sales summary (a), a callout generated by GLM-5.3-Flash
covers values in the final table row (partial occlusion). In the implementation-scope
presentation (b), DeepSeek-V4-Pro places the rightmost scenario card beyond
the slide boundary, clipping its title and text (canvas overflow).
The product-ranking slide (c), generated by GLM-5.3-Flash, contains an internal
contradiction (within-slide contradiction): its headline identifies Cooling Patch as
the volume leader, whereas the chart and accompanying
text rank Adhesive Bandages first.

\paragraph{Visual Failures.}
The quarterly business review (d) uses the same bullet
layout for monthly revenue trends and operating-quality
analysis on adjacent slides generated by Qwen3.7-Plus (generic template).
In the annual business scorecard (e), Opus 5.5 assigns similar
visual emphasis to dense table rows, weakening the
distinction between key findings and supporting details (disordered information).
The contest-ranking explanation (f), generated by Sonnet 5.5,
leaves a large lower region unused (bottom void).

\medskip
\noindent\begin{minipage}{\linewidth}
    \centering
    \includegraphics[width=0.70\textwidth]{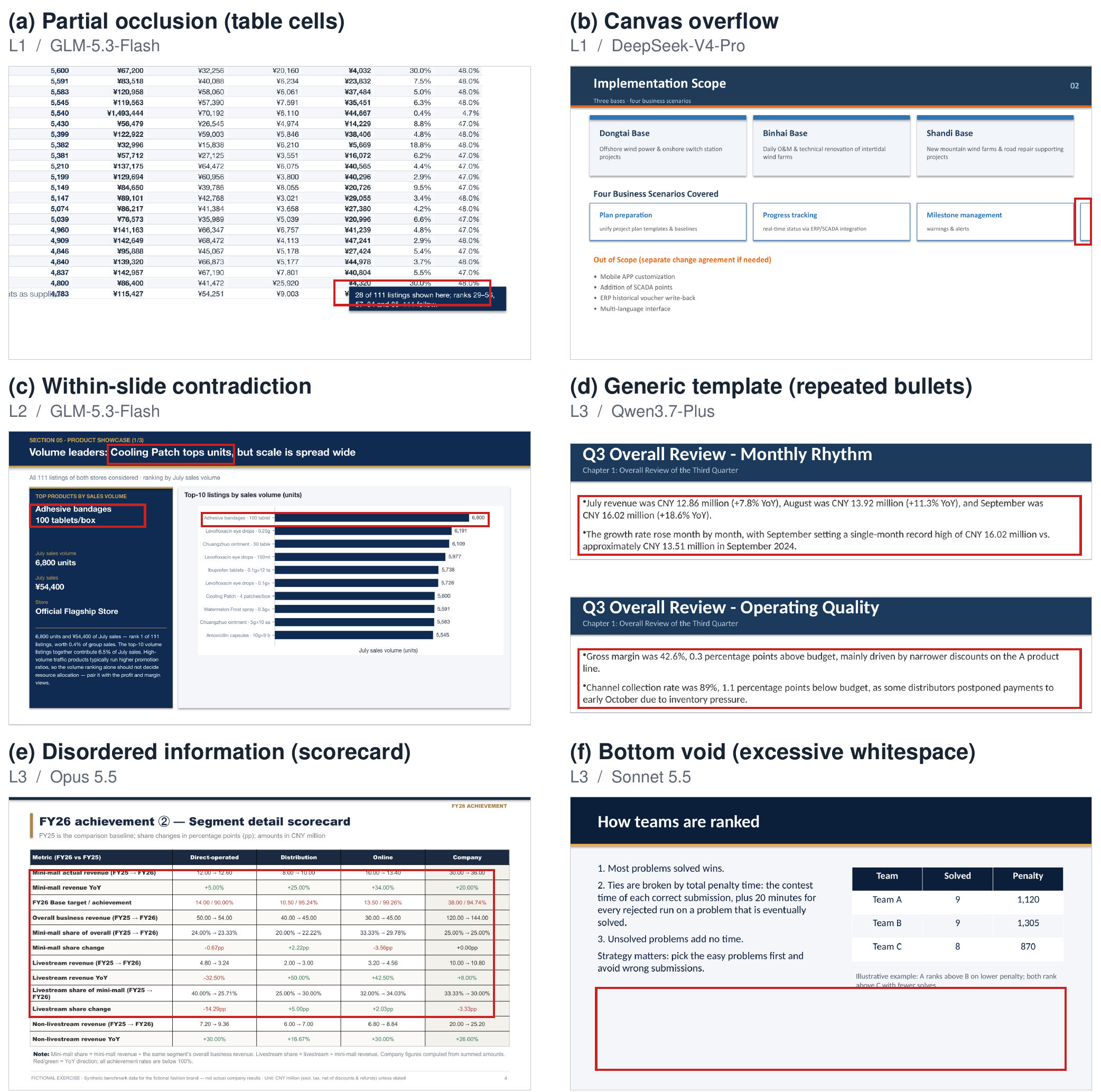}
    \captionsetup{skip=4pt}
    \captionof{figure}{\textbf{Representative structural, content, and visual failures.}
    (a) Partial occlusion of table cells;
    (b) canvas overflow at the slide boundary;
    (c) within-slide contradiction in sales rankings;
    (d) generic template across adjacent slides;
    (e) disordered information in a dense scorecard;
    and (f) bottom void whitespace.
    Red boxes localize the evidence. Panels include cropped
    excerpts of original slide renders; the original slide content is~unchanged.}
    \label{fig:app_qualitative_cases}
\end{minipage}

\clearpage
\subsection{Fine-Grained Case Atlas}
\label{app:fine_grained_examples}
Figure~\ref{fig:app_case_atlas} presents 41 examples across L1, L2, and L3.
Each row pairs slide evidence with an explanation. Each title follows the canonical diagnostic taxonomy in Tables~\ref{tab:app_l1_diagnostic_definitions}--\ref{tab:app_l3_diagnostic_definitions}, and the monospace tag beneath it indicates the evaluation level and scoring dimension or module across L1--L3 (including independent whitespace checks).
Red boxes mark localized findings where applicable. L2 explanations
identify the relevant source, task requirement, or cross-slide~comparison.

\medskip
\noindent\begin{minipage}{\linewidth}
{\centering
\includegraphics[page=1,width=0.96\linewidth]{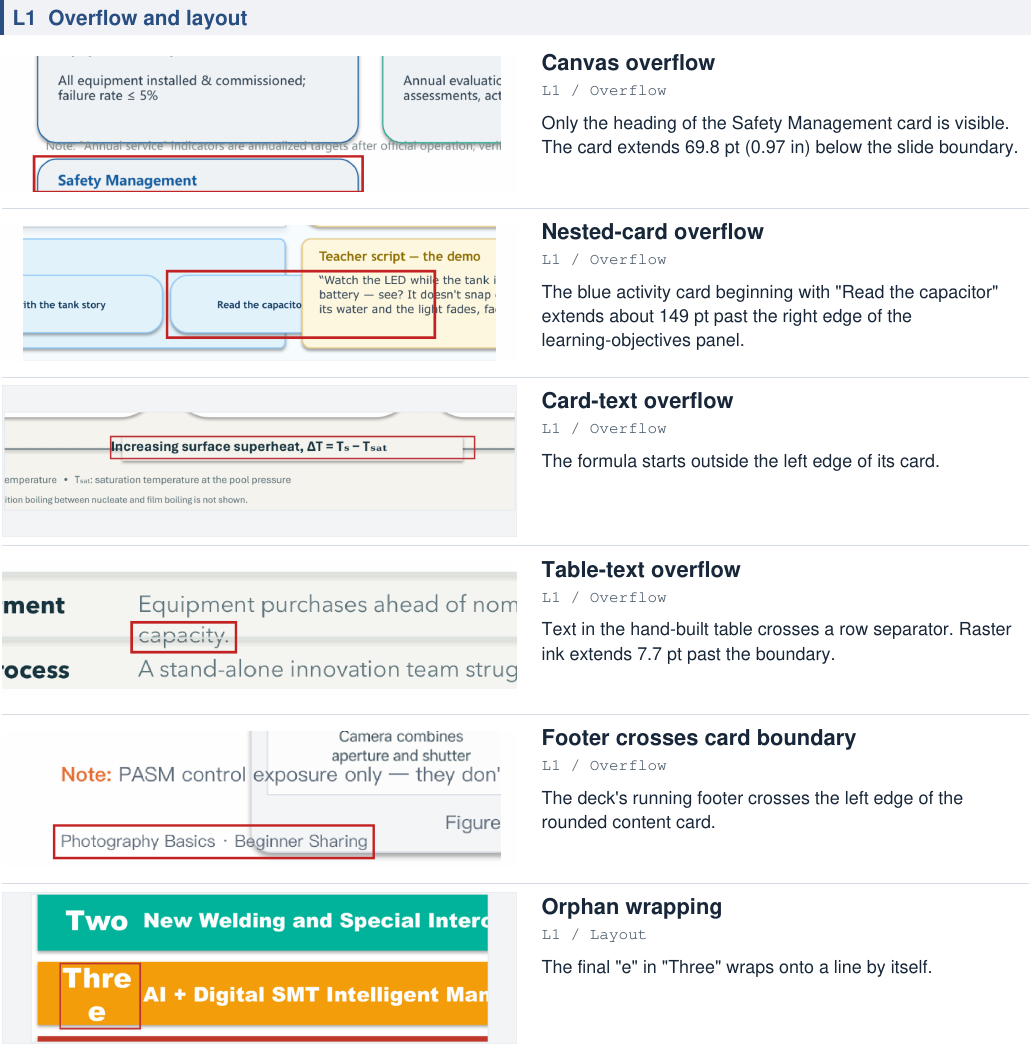}\par
}
\captionof{figure}{\textbf{Case atlas of structural, content, and visual failures.}
The atlas illustrates all 16 L1 defect types observed in the benchmark,
alongside six L2 and nineteen L3 examples.
\label{fig:app_case_atlas}}
\end{minipage}

\clearpage
\noindent\begin{minipage}{\linewidth}
{\centering
\includegraphics[page=2,width=0.96\linewidth]{figures/deskeval-unified-case-atlas.pdf}\par
}
\captionof*{figure}{\figurename~\ref{fig:app_case_atlas} (continued).}
\end{minipage}

\clearpage
\noindent\begin{minipage}{\linewidth}
{\centering
\includegraphics[page=3,width=0.96\linewidth]{figures/deskeval-unified-case-atlas.pdf}\par
}
\captionof*{figure}{\figurename~\ref{fig:app_case_atlas} (continued).}
\end{minipage}

\clearpage
\noindent\begin{minipage}{\linewidth}
{\centering
\includegraphics[page=4,width=0.96\linewidth]{figures/deskeval-unified-case-atlas.pdf}\par
}
\captionof*{figure}{\figurename~\ref{fig:app_case_atlas} (continued).}
\end{minipage}

\clearpage
\noindent\begin{minipage}{\linewidth}
{\centering
\includegraphics[page=5,width=0.96\linewidth]{figures/deskeval-unified-case-atlas.pdf}\par
}
\captionof*{figure}{\figurename~\ref{fig:app_case_atlas} (continued).}
\end{minipage}

\clearpage
\noindent\begin{minipage}{\linewidth}
{\centering
\includegraphics[page=6,width=0.96\linewidth]{figures/deskeval-unified-case-atlas.pdf}\par
}
\captionof*{figure}{\figurename~\ref{fig:app_case_atlas} (continued).}
\end{minipage}

\end{document}